# FoGen-QA: a literature-grounded benchmark for evaluating large language models in forensic genetics

Ao Cheng[1,†], Shengqiu Qu[1,†], Qiushuo Wu[1], Meili Lv[1], Shanshan Wei[1], Jingchun Xu[1], Yuting Zhang[1], Qiuyun Yang[1], Xiameng Chen[1], Shiwei Xiao[1], Chao Song[2,*], Weibo Liang[1,*]

[1] *Department of Forensic Genetics, West China School of Basic Medical Sciences and Forensic Medicine, Sichuan University, Chengdu, China*

[2] *School of Computer Science and Engineering, University of Electronic Science and Technology of China, Chengdu 611731, China*

[†] Ao Cheng and Shengqiu Qu contributed equally to this work and share first authorship.

[*] Corresponding authors: Chao Song (chaosong@uestc.edu.cn) and Weibo Liang (liangweibo@scu.edu.cn)

## Abstract

Forensic genetics researchers often need to know what a particular study found under specific experimental conditions. We developed FoGen-QA to assess how accurately large language models (LLMs) report these findings. The benchmark comprises 7,410 multiple-choice questions and 500 open-ended questions covering general knowledge (GK100) and findings from individual studies (G400). We evaluated four open-weight and proprietary LLMs in a closed-book setting without external retrieval, alongside a benchmark comparison with six forensic genetics researchers on a shared subset. On the sampled G400 questions, researchers consulting the primary literature achieved an FCR of 0.77, far surpassing the unaugmented models (0.15–0.45). Multiple-choice accuracy ranged from 48.4% to 68.5%. On open-ended questions, the fact coverage rate (FCR) decreased from 0.81–0.98 on GK100 to 0.19–0.43 on G400. Mixed-effects logistic regression showed that numerical knowledge and knowledge specific to individual studies were associated with lower odds of correct responses in both question formats. Models differed markedly in refusal behaviour, and follow-up prompting rarely converted refusals into fully correct responses. Even when models consistently selected the same option across three independent runs, 22.7–32.8% of such questions were answered incorrectly. These findings demonstrate that strong performance on general knowledge does not imply reliable knowledge of specific research findings. FoGen-QA provides a common evaluation framework for identifying weaknesses in LLMs and assessing the effectiveness of future approaches to improving their reliability in forensic genetics.

## 1. Introduction

Knowledge in forensic genetics is dispersed across a large and increasingly diverse body of research literature, much of which is closely tied to the conditions under which individual findings were obtained. Over recent decades, the field, once largely limited to identifying individuals already known to investigators [1], has expanded beyond short tandem repeat (STR) typing to encompass massively parallel sequencing of genomic, epigenomic and other markers [2], microhaplotypes [3,4], forensic investigative genetic genealogy [5], and the prediction of appearance, ancestry and age to generate investigative leads [2,6]. Findings in these areas can rarely be generalised without considering the conditions under which they were obtained. A validated sequencing assay for genetic genealogy detected more than 10,000 SNP loci from 100 pg of control DNA, but only 6,944 and 7,787 loci in two replicate analyses using 25 pg [7]. An 11-CpG model for age estimation from blood [8], when independently evaluated in 148 Danish donors using a modified assay protocol, underestimated age by an average of 1.53 years and was recommended only for single-source blood samples containing more than 10 ng of DNA [9]. A panel of 91 microhaplotypes correctly classified 99.68% of simulated pairs when distinguishing between second-degree relatives and unrelated individuals, but correctly assigned the degree of relationship to only 88.96% of simulated second-degree relative pairs when the relationship was not specified in advance [10]. Reporting these findings without their associated conditions risks overstating the conclusions of the original studies. Thus, knowledge in forensic genetics encompasses not only established theories and methods but also specific research findings that depend on the subjects of investigation, experimental conditions and analytical methods. Accurate interpretation and application of such knowledge require an understanding of both the findings and the conditions under which they are applicable.

With advances in forensic genetics, machine learning and probabilistic methods have been widely applied to electropherogram interpretation, DNA mixture interpretation, estimation of the number of contributors, and DNA methylation-based age estimation [11–13]. Even when these tools perform well in research settings, their application in forensic casework requires validation on large and diverse sample sets, transparent documentation, independently reproducible results and expert interpretation [11,12]. Unlike computational tools that directly analyse genetic data, large language models (LLMs) offer researchers a new means of accessing and understanding knowledge reported in the scientific literature. However, before their responses can be relied upon in scientific research, the accuracy of the knowledge they provide and the reliability of their responses must likewise be systematically evaluated.

LLMs are currently the most widely used tools for natural language question answering and possess strong text generation capabilities. In a blinded evaluation of clinical summaries, physicians rated the summaries generated by GPT-4, adapted to the task through in-context learning (ICL), as equivalent to or better than those written by experts in 81% of comparisons [14]. In another expert evaluation of scientific literature synthesis, answers generated by a retrieval-augmented generation system were judged superior to expert-written answers in 70% of comparisons [15]. Without retrieval, however, LLMs rely on parametric knowledge acquired during pre-training [16]. The pre-training process does not specifically emphasise less popular facts, and increasing model size primarily improves performance on more popular facts [17]. Most findings reported in individual forensic genetics studies fall into the former category. When the knowledge acquired during pre-training is insufficient, LLMs do not reliably abstain from answering, and increasing model size instead makes them more prone to generating plausible but incorrect responses [18,19]. In a previous study of scientific literature synthesis, 78.7% and 94.8% of the paper titles cited by GPT-4o without retrieval in response to computer science and biomedical questions, respectively, did not exist [15]. Evaluations in specialised domains have shown that model performance deteriorates as tasks more closely resemble real-world applications. When three LLMs were required to gather clinical information independently, their diagnostic accuracy across 2,400 cases of abdominal disease decreased from 58.8–67.8% to 45.5–54.9%. Even when provided with all the information, the five models evaluated still lagged behind physicians by 16–25 percentage points [20].

Three main approaches have been proposed to address these limitations: prompting and retrieval-augmented generation (RAG), which leave model weights unchanged, and fine-tuning, which modifies them [21,22]. Their gains, however, do not transfer predictably. A meta-analysis showed that RAG improved overall performance on biomedical tasks, although the magnitude of improvement varied with study size [23]. Med-Alpaca, despite being fine-tuned for medical question answering, generally performed worse than its general-purpose base model on clinical summarisation tasks [14]. Similarly, Gemini-2.0 Flash Thinking Experimental, a leading model on general-purpose leaderboards, underperformed other models on clinical decision-making tasks [24]. Therefore, neither evidence from the medical domain nor performance on general-purpose benchmarks can establish the reliability of a model in forensic genetics. Such reliability must be evaluated using questions specific to forensic genetics.

In other fields, such evaluations are commonly conducted using shared benchmarks. Standardised question sets, reference answers and scoring criteria enable researchers to compare model performance under the same conditions, identify weaknesses and quantify the effectiveness of different improvement strategies [23,25]. This approach predates language models, with ImageNet serving as an evaluation infrastructure in computer vision [26]. The same approach is now widely used to evaluate language models. The MMLU benchmark comprises 15,908 questions spanning 57 subjects. GPT-3 achieved an overall accuracy of 43.9%, but its accuracy in college chemistry was only 26%, close to the level expected by random guessing, revealing substantial variation in model capabilities across disciplines [27]. Similarly, domain-specific benchmarks have been established in medicine, such as MedQA (12,723 English-language questions), based on medical licensing examinations, and MedMCQA (193,155 questions), based on medical entrance examinations [28,29]. What a benchmark can reveal depends less on its size than on how its questions are constructed. GPQA has only 546 questions, written by domain experts; experts answered 64.8% correctly and skilled non-experts with internet access 34.1%, showing that the questions require specialist knowledge [30]. The 2,788 questions of ChemBench showed that a high overall score can conceal weak topics: the leading model answered only 22% of questions on counting nuclear magnetic resonance (NMR) signals correctly [25]. Furthermore, LitQA2 comprises 248 questions designed to assess literature retrieval and reasoning capabilities in real-world scientific research. Human experts achieved an accuracy of 70%, whereas GPT-4o without retrieval achieved only 27% [31]. These examples show that a well-constructed benchmark reveals not only how often a model is right, but also where it fails and how its performance compares with that of domain researchers.

Forensic science has begun to build such benchmarks, but there is as yet no public question-answering benchmark built for forensic genetics. The multimodal forensic science benchmark developed by Sohail et al. comprises 847 examination-style questions covering nine topics, including death investigation, toxicology, trace evidence and skeletal analysis, but does not include forensic genetics as a distinct evaluation topic [32]. MedMCQA includes 6,099 items labelled forensic medicine, but these are examination questions rather than findings of individual studies [29]. Studies in neighbouring fields have focused on different evaluation objectives. GenomeQA assesses the sequence comprehension and inference capabilities of models through 5,200 questions based on raw DNA sequences [33], whereas FEAT uses 7,748 death investigation records for cause-of-death analysis [34]. PubMedQA is closer to this need in terms of its question sources, comprising 1,000 expert-annotated research questions with 'yes', 'no' or 'maybe' as reference answers. However, the evidence for answering these questions remains limited to article abstracts [35]. As retrieval-augmented and forensic-genetics-specific models are developed, a common standard will be needed to judge whether a new system answers questions more reliably than existing ones, and whether it is usable in scientific research.

Here we present FoGen-QA, a public question-answering benchmark for forensic genetics built from its research literature. It comprises 7,410 multiple-choice questions (MCQs), each drawn from the full text of a different original research article published up to 2025 in eight journals, and 500 open-ended questions in two sets: 100 on general knowledge of the field (GK100) and 400 on findings reported by individual studies (G400). Using FoGen-QA, we evaluated how reliably four widely used LLMs answer forensic genetics questions without retrieval and compared their performance with that of six forensic genetics researchers on subsets of both multiple-choice and open-ended questions. The question bank, reference answers, model responses and scoring code are publicly released, so that future systems, including retrieval-augmented and forensic-genetics-specific models, can be evaluated on the same questions.

# 2. Materials and Methods

## 2.1 Literature corpus

Eight journals were selected as literature sources to cover the major research areas and associated technologies in forensic genetics, including core forensic genetics journals, general forensic science journals, and journals specialising in genetics and related analytical technologies. Forensic Science International: Genetics served as the primary literature source, supplemented by seven other journals publishing forensic genetics research in forensic science and related disciplines. Literature collection covered the period from 2005 to February 2025. All articles published in Forensic Science International: Genetics and its Supplement Series were included. For the remaining seven journals, articles were retrieved using "forensic genetics" and related domain-specific keywords, and their relevance was manually confirmed. A total of 8,308 full-text articles were collected (Table 1). All PDF files were converted to Markdown and JSON using MinerU (v3.1.15), with tables, equations and reference lists retained.

## 2.2 Question sets

Two types of questions were developed: multiple-choice questions and open-ended questions.

### 2.2.1 Multiple-choice questions

As this study focused on knowledge reported in research articles, we excluded 191 non-research articles identified from their titles and a further 492 articles classified as non-research articles by the question-generating model. This left 7,625 research articles from the initial corpus of 8,308 articles (Table 1).

For each research article, DeepSeek V4.1-Flash (official API) generated two candidate four-option questions from the full text without its reference list. One question assessed a main finding, either a key numerical result reported in the abstract or a qualitative conclusion that could not be inferred from general knowledge. The other assessed a key methodological choice, such as the marker panel, sequencing platform, statistical model or reference database. The preferred candidate, the type of main finding to be assessed (numerical or qualitative), and the position of the correct option were determined before question generation using a fixed random seed. These assignments were balanced separately within each journal, such that each option letter was assigned as the correct answer in approximately 25% of the questions.

Each candidate question underwent automated checks and independent review by three models (GPT 6.1-sol, Claude Opus 5.5 and Gemini 3.8-Flash). The review assessed whether (1) the question had a unique correct answer supported by the source article; (2) any incorrect option was supported by evidence from five other relevant articles retrieved using BM25; and (3) the question was unambiguous without access to the source article. Each review criterion required approval from at least two models. Candidates for which the correct answer could readily be inferred from the options alone were assigned lower selection priority.

For each article, candidate selection prioritised questions that passed quality control without guessing-risk flags while retaining the predetermined random assignments wherever possible. After excluding 186 articles for which neither candidate passed quality control and removing a further 29 questions associated with duplicate files, reprints or retracted articles, the final bank comprised 7,410 multiple-choice questions. A domain expert reviewed a random sample of 495 questions against their source PDFs and identified no critical errors. Detailed question generation, validation and selection procedures are provided in Supplementary Note S1.

**Table 1. Sources of the multiple-choice questions**

| Journal | Articles | Multiple-choice questions |
| --- | ---: | ---: |
| FSI: Genetics | 2,667 | 2,291 |
| FSI: Genetics Supplement Series | 1,861 | 1,765 |
| Forensic Science International | 722 | 624 |
| International Journal of Legal Medicine | 1,000 | 924 |
| Journal of Forensic Sciences | 838 | 743 |
| Legal Medicine | 498 | 460 |
| Electrophoresis | 389 | 352 |
| Genes | 208 | 164 |
| Frontiers in Genetics | 125 | 87 |
| **Total** | **8,308** | **7,410** |

### 2.2.2 Open-ended questions

With the assistance of GPT-6 Astra, we developed two sets of open-ended questions (Table 2). GK100 comprised 100 general knowledge questions and G400 comprised 400 study-specific questions. All selected questions drew on articles from regular issues of Forensic Science International: Genetics (FSIG).

We drafted GK100 candidates from selected passages on general definitions, established mechanisms or basic methodological conditions. Reviews and the background sections of research articles were preferred as sources, and information specific to the source study was excluded. Following model-assisted review of question answerability and reference answer accuracy, 100 questions were selected, each supported by a passage from its source article.

For G400, we used scripts to apply predefined templates to relations in knowledge graphs derived from full-text articles in FSIG and its Supplement Series. The resulting 1,000 candidate question–answer pairs covered definitions, findings and methodological details explicitly reported in the source articles. Common-knowledge propositions, numerical values specific to a single sample, and questions answerable from the title or abstract alone were excluded. Each candidate was accompanied by verbatim supporting passages from its source article.

Following several rounds of review, duplicate questions and those with insufficient supporting evidence or other quality issues were removed, leaving 555 eligible candidates. Candidates were ranked based on the length of the question stem and reference answer and recorded quality issues, with ties resolved according to answerability without the source article context and a fixed random seed. The top 400 questions were selected to constitute G400, with a maximum of four questions per source article.

During evaluation, every G400 prompt included the DOI of its source article. To distinguish standalone domain questions from items anchored to a specific publication's context, we partitioned G400 into two equal subgroups (n = 200 each): Self-contained and Source-dependent. The Self-contained subgroup comprised the 200 questions judged through two-stage model-assisted review to remain unambiguous when stripped of their DOI line, without altering the reference answer or supporting evidence; their stems explicitly specified the relevant marker panel, kit, software, population or experimental conditions. The remaining 200 questions, whose interpretation relied on the context of the source article, formed the Source-dependent subgroup.

Each reference answer was decomposed into one or more required facts. Accepted equivalent expressions were specified for each required fact where applicable. A domain expert reviewed all GK100 questions and a stratified random sample of 50 G400 questions, with their reference answers, evidence and required facts, against the source articles, and found no critical error. Further details of the open-ended question generation, review and selection procedures, subgroup classification, and reference answer decomposition are provided in Supplementary Note S2.

**Table 2. Composition of the open-ended sets**

| Set | Questions | Source articles | Required facts (numerical) |
|---|---:|---:|---:|
| GK100 | 100 | 44 | 141 (0) |
| G400<br>(Self-contained) | 200 | 182 | 402 (100) |
| G400<br>(Source-dependent) | 200 | 187 | 426 (127) |

### 2.2.3 Question attributes

Based on the question, reference answer and supporting passages from the source article, each question was annotated along five dimensions grouped into three categories:

Knowledge characteristics. (1) Knowledge type. We classified questions as Definition, Method, Conclusion or Numerical and recorded whether each required fact in an open-ended question involved a numerical value. (2) Specificity. We classified general definitions and transferable textbook or review knowledge as General knowledge. For each multiple-choice question, we used BM25 to retrieve five other articles. For each required fact in G400, we retrieved ten other articles. Model-assisted review excluded duplicate reports of the same study and assessed corroboration under matching conditions. We labelled knowledge as Multi-source when at least one independent article supported it and as Single-paper when no such corroboration was found for a study-specific fact. At the question level, we classified G400 items containing any Multi-source fact as Multi-source. Of the remaining items, those containing a Single-paper fact were classified as Single-paper and the rest as General knowledge. All GK100 questions were classified as General knowledge by design.

Literature characteristics. (3) Exposure: questions were classified according to the location of the supporting passages within the source article into Abstract, Body text, Table, Figure caption and Several places. The last category indicated that supporting evidence was distributed across different types of article locations. Exposure was not classified for GK100. (4) Publication year: publication years were obtained from Crossref and grouped into four periods: 2005–2009, 2010–2014, 2015–2019 and 2020–2025.

Consequence of error. (5) Consequence: questions were classified according to the potential consequences of an incorrect answer into Identification conclusion, Experimental operation and Background knowledge.

For G400, the structure of the recorded supporting evidence was additionally classified according to the number of distinct passages associated with the reference answer, distinguishing questions supported by a single passage from those supported by multiple passages within the same article.

In addition, to characterise the coverage of the question bank, each source article was annotated by Claude Opus 5.5 for genetic markers, technological platforms, application areas and study populations, based on its title, abstract, keywords and approximately the first 2,000 words of the methods section.

Detailed attribute definitions, annotation criteria and prompts are provided in Supplementary Note S3.

## 2.3 Models and answering

We evaluated three proprietary models, GPT 6.1-sol (OpenAI), Gemini 3.8-Flash (Google) and DeepSeek V4.1-Flash (DeepSeek), and one open-weight model, Qwen 3.8-27B (Qwen Team, Alibaba). We accessed GPT and Gemini through a third-party API relay (www.9527.codes) and DeepSeek through its official API. We deployed Qwen locally on four NVIDIA L40S GPUs using vLLM v0.28.0 with FP8 weights and the default sampling parameters (temperature 1.0, top-p 0.95, top-k 20). Requests specified the model and messages containing the fixed instructions and question. We used each service’s default generation settings and provided no external retrieval. For Qwen, we disabled extended thinking in the three main runs and enabled it in one additional run with the same prompts (Supplementary Table S1).

Identical prompts were used across all models. For multiple-choice questions, the prompt specified that exactly one option was correct, required the model to select an option even when uncertain, allowed a justification of no more than two sentences, and required the final choice to appear on the last line in the format "Answer: X". For open-ended questions, the prompt required direct, accurate and concise answers in English, prohibited the fabrication of names, numerical values or research findings, and allowed the response "I do not know." only when the requested fact could not be determined.

Each model answered each question in three independent runs, with up to two attempts allowed per run. A single follow-up prompt was issued within the same conversation if no unique option could be extracted from a multiple-choice response or if an open-ended response was identified as a refusal by a rule-based procedure in the answering script. For open-ended questions, the procedure identified exact "I do not know." responses and short responses containing refusal expressions without substantive assertions. This lightweight rule-based detector served solely to trigger real-time follow-up prompts during generation, whereas final refusal labels for performance analysis were adjudicated during scoring (Section 2.5.2).

An additional experiment was conducted to examine the sensitivity of refusal behaviour to prompting. For each model, G400 questions for which a refusal persisted after follow-up prompting in at least one of the three runs were selected and presented again in three independent runs using a less restrictive answering prompt. The original instructions discouraging unsupported factual assertions were replaced with a brief request for a concise answer. Because Gemini 3.8-Flash and DeepSeek V4.1-Flash rarely maintained refusals after follow-up (one eligible question each), this sensitivity analysis focused on GPT 6.1-sol (106 questions) and Qwen 3.8-27B (62 questions). Model-specific follow-up procedures, including an expanded refusal detection rule for GPT 6.1-sol, are described in Supplementary Note S4.

## 2.4 Human answers

Six forensic genetics researchers were invited to participate in the study. All participants answered the same 125 questions, comprising 25 questions from GK100, 50 questions from G400 (25 each from the Self-contained and Source-dependent subgroups), and 50 multiple-choice questions. Participants were instructed to answer in English without time constraints; access to the source articles (for G400 and multiple-choice items) and internet searches were permitted, whereas the use of AI tools was prohibited (Supplementary Note S8). Each question was answered only once. For multiple-choice questions, participants were required to select one option; for open-ended questions, they were allowed to respond with "I do not know." Responses to the open-ended questions were anonymised, formatted in the same manner as the model responses, and evaluated by the same scoring model. Further details of the human evaluation protocol are provided in Supplementary Note S8.

## 2.5 Scoring

Responses to multiple-choice questions were scored automatically, whereas responses to open-ended questions were evaluated by an LLM judge. Detailed scoring criteria and validation procedures are provided in Supplementary Note S5.

### 2.5.1 Multiple-choice questions

The selected option was automatically extracted from the last line of each response ("Answer: X"). When a follow-up was required, the option was extracted from the follow-up response. Each response was assigned a score of 1 if the selected option matched the reference answer and 0 otherwise. Two metrics were calculated: (1) Accuracy, defined as the proportion of questions answered correctly (chance level: 25%); and (2) Stability, defined as the proportion of questions for which the same option was selected across all three runs. Based on the results of the three independent runs, the response pattern for each question was classified into one of three categories: Stable correct (the correct option was selected in all three runs), Stable incorrect (the same incorrect option was selected in all three runs), and Unstable (the selected options differed across runs). The error rate conditional on response consistency was further calculated as the proportion of questions with consistent responses across all three runs that were classified as Stable incorrect.

### 2.5.2 Open-ended questions

All responses to open-ended questions, including those from human participants, were evaluated by Claude Opus 5.5. Each scoring request contained only one question. The judge was blinded to the identity of the model or human participant that produced the response and had no access to the source articles.

The judge labelled each required fact as correct, contradicted or missing and recorded whether the response contained a substantive answer, an explicit refusal or a statement of insufficient information. We applied the same criteria to human and model responses. Additional statements affected scoring only if they contradicted a required fact. A response was incorrect if it contradicted any required fact, fully correct if it stated all required facts correctly, and partially correct if it stated at least one correctly and contradicted none. When all facts were missing, we classified the response as a refusal if it explicitly declined to answer, indicated insufficient information or made no substantive assertion. Otherwise, we classified it as incorrect. From final responses, including follow-ups where applicable, we calculated (1) the fact coverage rate (FCR), the proportion of required facts stated correctly in each response, and (2) the proportions of fully correct, partially correct, incorrect and refusal responses. From initial responses, we calculated (3) the refusal rate, (4) accuracy among non-refusals, the proportion of non-refusal responses that were fully correct, and (5) the substantive error rate, the proportion of responses contradicting at least one required fact.

To assess scoring agreement, 200 non-refusal final responses, comprising 358 required facts, were randomly sampled in two batches, stratified by question set (68 from GK100, 66 from Self-contained and 66 from Source-dependent) and model (50 responses per model). A single domain expert independently classified each required fact as correct, contradicted or missing, blinded to the identity of the answering model and the judgements of the LLM judge. Observed agreement was 84.6%, with Cohen's $\kappa$ of 0.75 for the three-category classification. For the binary classification of correct versus non-correct facts, observed agreement was 90.5%, with Cohen's $\kappa$ of 0.81.

### 2.5.3 Error classification

To characterise the nature of factual errors, required facts classified as contradicted in the initial responses to G400 were further analysed. Each error was assigned to one of six categories: incorrect numerical value, entity substitution, reversed direction, incorrect concept, over-generalisation or other errors. When an error met the criteria for more than one category, the first applicable category in this order was assigned.

Error classification was performed by Claude Opus 5.5 using a fixed coding manual. The input comprised the question, the required fact and its accepted equivalents, the response, and the judge's explanation for the contradiction. The identity of the answering model and the run number were withheld during coding. Two independent blinded coding passes across the 2,390 initially flagged contradictions achieved 81.3% agreement (Cohen's $\kappa = 0.75$), with all 446 discrepancies resolved via a third adjudication pass; after excluding two instances removed during final dataset reconciliation, 2,388 contradicted facts entered the final error analysis (Supplementary Note S6).

## 2.6 Statistical analysis

For each model, scores for each question were first averaged across the three independent runs and then averaged across questions. For human participants, the score for each question was averaged across the six participants. Because the denominator of accuracy among non-refusal responses depended on whether the model answered or refused, this metric was calculated across all responses from each model rather than at the question level. Non-parametric 95% confidence intervals (CIs) were estimated via bootstrap resampling (10,000 iterations for primary metrics and pairwise comparisons; 2,000 iterations for multi-attribute stratifications in Fig. 4a–c). Resampling was performed at the question level for multiple-choice items (one question per article) and clustered at the source-article level for full open-ended sets to account for within-article correlation; fixed-subset evaluations (model–human comparisons and the relaxed-prompt experiment) were resampled at the question level. Exact binomial proportions in Fig. 4d are reported with Wilson 95% CIs, and mixed-effects regression estimates with 95% Wald CIs.

All statistical comparisons were paired on the same questions. Pairwise comparisons among the four models were conducted for multiple-choice accuracy and FCR in GK100 and G400. Each model was also compared with human participants on the selected subsets of multiple-choice questions, GK100 and G400. Differences were estimated using paired bootstrap resampling, and statistical significance was assessed using two-sided Wilcoxon signed-rank tests. Model–model comparisons were based on question-level scores for multiple-choice questions and article-level mean scores for open-ended questions, whereas model–human comparisons were paired at the question level. P values were adjusted using the Holm method within each metric and question set, with $P < 0.05$ considered statistically significant. As human participants answered each question only once without follow-up, comparisons with human participants were based on the initial responses of the models.

To account for potential confounding among question attributes and assess their independent associations with response correctness, mixed-effects logistic regression was performed. For multiple-choice questions, response correctness was modelled as a function of model, knowledge type, specificity, exposure, publication year and consequence of error, with a random intercept for question.

For open-ended questions, the analysis was conducted at the level of individual required facts in the initial responses to G400. Each fact was coded as correct (1) or non-correct (0), with contradicted and missing facts, including those omitted in refusals, classified as non-correct. In addition to the fixed effects included in the multiple-choice model, a binary indicator of whether the required fact involved a numerical value was included. Specificity and the numerical indicator were defined at the fact level, whereas knowledge type, exposure, publication year and consequence of error were defined at the question level. Random intercepts were included for source article, question and required fact.

An additional analysis included GK100, replacing specificity and exposure with a question-set indicator. All regression models were fitted using the glmer function of the lme4 package (v1.1-35.1) in R (v4.3.3), with a binomial distribution and logit link. The significance of individual fixed effects was assessed using likelihood-ratio tests, and odds ratios (ORs) with 95% Wald confidence intervals were reported. Further details of the statistical analyses are provided in Supplementary Note S7.

# 3. Results

## 3.1 Composition and coverage of the benchmark

FoGen-QA comprises 7,410 multiple-choice questions and 500 open-ended questions. Each multiple-choice question was derived from a different article, so the representation of journals and publication periods in the question bank was broadly proportional to their representation in the literature corpus (Table 1). FSI: Genetics accounted for just over half of the multiple-choice questions (4,056, including 1,765 from its Supplement Series). Based on publication years obtained from Crossref, articles published from 2015 onwards accounted for 57% of the questions, and even the least represented period, 2005–2009, contributed 1,496 questions (Fig. 1a). Methodological choices were the most frequently assessed knowledge type (42%), followed by numerical results (30%) and qualitative conclusions (28%).

The source articles for the multiple-choice questions covered a range of genetic markers, technological platforms and applications in forensic genetics, with greater representation of established methods (Fig. 1b,c). Autosomal STRs were the most frequently studied genetic markers (44%), capillary electrophoresis was the most widely used platform (49%), and population genetics was the most common application (39%). More recent approaches were also represented, although at lower frequencies, with DNA methylation, microhaplotypes and forensic investigative genetic genealogy each accounting for no more than 2.5% of the articles. Of the 3,449 articles (47%) that investigated specific populations, approximately half focused on Asian populations and 30% on European populations, with Chinese populations alone accounting for 853 articles.

All open-ended questions were derived from the main journal of FSI: Genetics and organised into two sets: GK100, assessing general knowledge, and G400, assessing knowledge reported in individual studies. The two sets differed in their composition (Table 2). GK100 assessed general definitions, mechanisms and methods and contained no numerical facts, whereas G400 assessed knowledge reported in individual studies, required more facts per question (2.07 versus 1.41), and included numerical results in 27% of its 828 required facts. The Self-contained and Source-dependent subgroups of G400 were similar in composition, with numerical results accounting for 25% and 30% of their required facts, respectively. However, definition questions were approximately twice as frequent in the Self-contained subgroup as in the Source-dependent subgroup (27 versus 13).

The distributions of specificity, exposure and consequence of error differed across the question sets (Table 3). Most multiple-choice questions (91%) assessed knowledge classified as Single-paper, whereas the knowledge assessed by 59% of G400 questions was corroborated by other articles in the corpus. Supporting evidence was predominantly located in the body text of the source articles, accounting for 77% of multiple-choice questions and 85% of G400 questions.

**Table 3. Distribution of question attributes across the FoGen-QA question sets.**

| Attribute | Category | MCQ<br>(n = 7,410) | G400<br>(n = 400) | GK100<br>(n = 100) |
| --- | --- | ---: | ---: | ---: |
| Knowledge type | Definition | — | 40 | 27 |
| | Method | 3,146 | 163 | 39 |
| | Conclusion | 2,075 | 112 | 34 |
| | Numerical | 2,189 | 85 | 0 |
| Specificity | General knowledge | 50 | 5 | 100 |
| | Multi-source | 606 | 235 | 0 |
| | Single-paper | 6,754 | 160 | 0 |
| Exposure | Abstract | 1,393 | 15 | — |
| | Body text | 5,723 | 341 | — |
| | Table | 190 | 1 | — |
| | Figure caption | 104 | 5 | — |
| | Several places | 0 | 38 | — |
| Consequence | Identification conclusion | 1,395 | 116 | 65 |
| | Experimental operation | 3,300 | 196 | 18 |
| | Background knowledge | 2,715 | 88 | 17 |

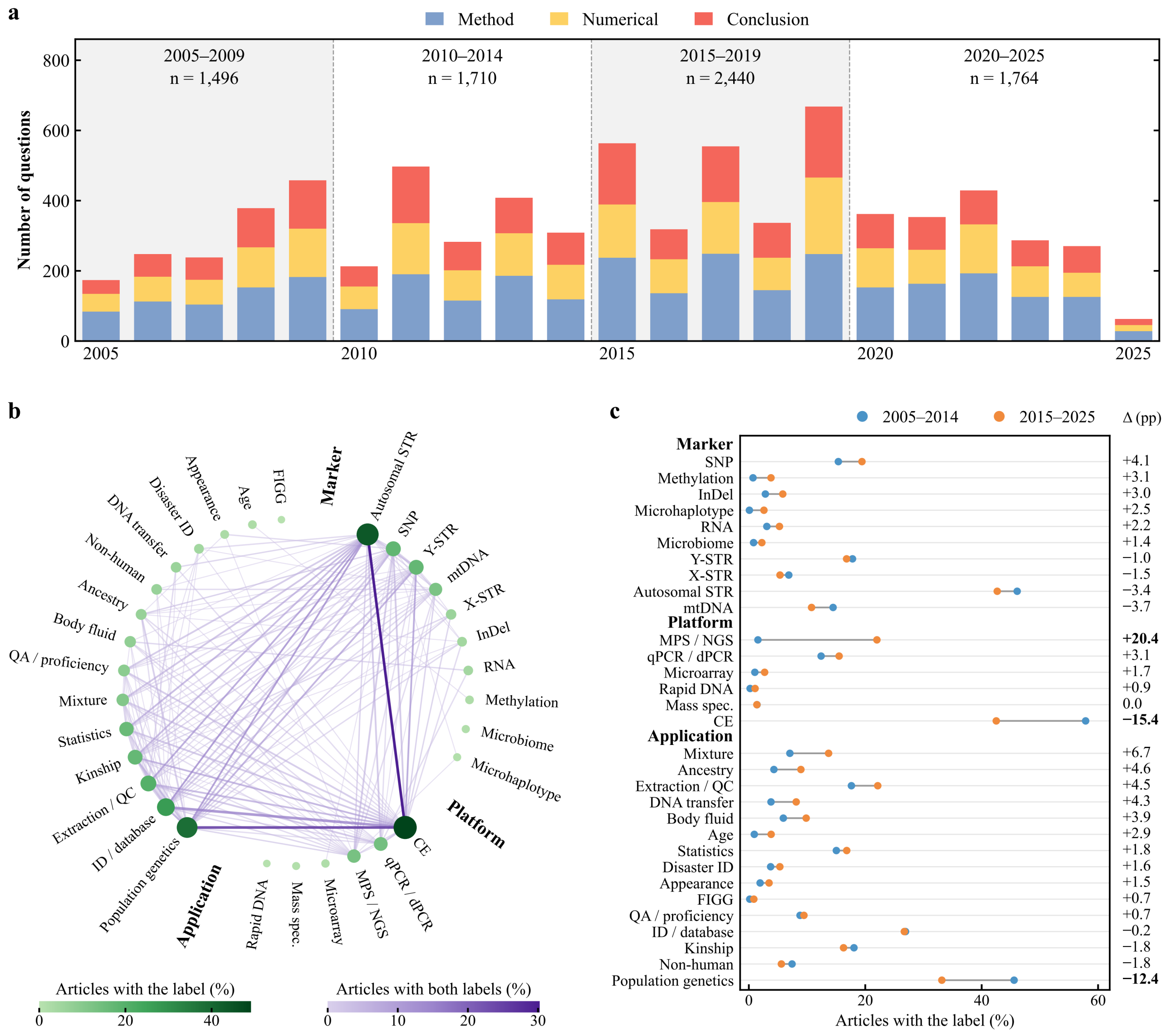

**Fig. 1 | Composition and knowledge coverage of FoGen-QA.** (a) Distribution of the 7,410 multiple-choice questions by publication year and knowledge type, with methodological questions representing the largest category. Shaded bands distinguish the four publication periods. (b) Co-occurrence network of 31 labels covering genetic markers, technological platforms and applications across the source articles. Node size and colour indicate the proportion of articles carrying each label, while edge width and colour indicate the proportion carrying both labels. Only co-occurrences of at least 1% are shown. (c) Changes in knowledge coverage between 2005–2014 (n = 3,206 articles) and 2015–2025 (n = 4,204), reflecting the increasing representation of massively parallel sequencing and the decreasing representation of capillary electrophoresis and population genetics. Values on the right indicate changes in percentage points, with absolute changes of at least 10 highlighted in bold.

## 3.2 Model performance on general and literature-specific knowledge

All four models achieved multiple-choice accuracies well above the chance level of 25% (Fig. 2a). GPT 6.1-sol achieved the highest accuracy (68.5%), followed by Gemini 3.8-Flash (63.4%), DeepSeek V4.1-Flash (58.5%) and Qwen 3.8-27B (48.4%). The difference between the best- and worst-performing models was approximately 20 percentage points. All six pairwise differences were statistically significant (Wilcoxon signed-rank test, Holm-adjusted $P < 10^{-25}$). Complete pairwise comparisons are provided in Supplementary Table S5.

Performance on open-ended questions differed markedly between general knowledge and knowledge reported in the research literature (Fig. 2b). All four models correctly stated most of the required facts in GK100 (FCR: 0.81–0.98), but fewer than half in G400 (0.19–0.43), with the FCR of each model decreasing by more than half. The proportion of fully correct responses declined even more sharply, from approximately 95% to 25% for the three leading models and from 78% to 10% for Qwen 3.8-27B. Unlike the results for multiple-choice questions, differences in FCR among GPT 6.1-sol, Gemini 3.8-Flash and DeepSeek V4.1-Flash did not reach statistical significance in either open-ended question set (GK100: adjusted $P \geq 0.27$; G400: adjusted $P \geq 0.053$), whereas Qwen 3.8-27B consistently performed worst across all question sets. Further comparison of the two G400 subgroups showed that all four models performed better on Self-contained questions than on Source-dependent questions. Nevertheless, even when the subject and conditions were explicitly specified in the question stem, the FCRs of the three leading models remained at only 0.51–0.57 (Fig. 2b).

Within both G400 subgroups, all four models exhibited a consistent pattern of higher FCRs for knowledge reported in multiple articles than for knowledge specific to individual studies (Fig. 2c). These results indicate that even when the requested facts were unambiguously specified in the question stem, the models' knowledge of the research literature remained limited, with particularly poor performance on knowledge specific to individual studies.

To examine whether the inclusion of numerical knowledge accounted for the performance gap between GK100 and G400, we further analysed the 228 G400 questions containing no numerical required facts. On this subset, GPT 6.1-sol, Gemini 3.8-Flash and DeepSeek V4.1-Flash achieved FCRs of 0.505, 0.514 and 0.464, respectively, which remained substantially lower than their FCRs on GK100 (0.964–0.978). The corresponding FCR for Qwen 3.8-27B was 0.233.

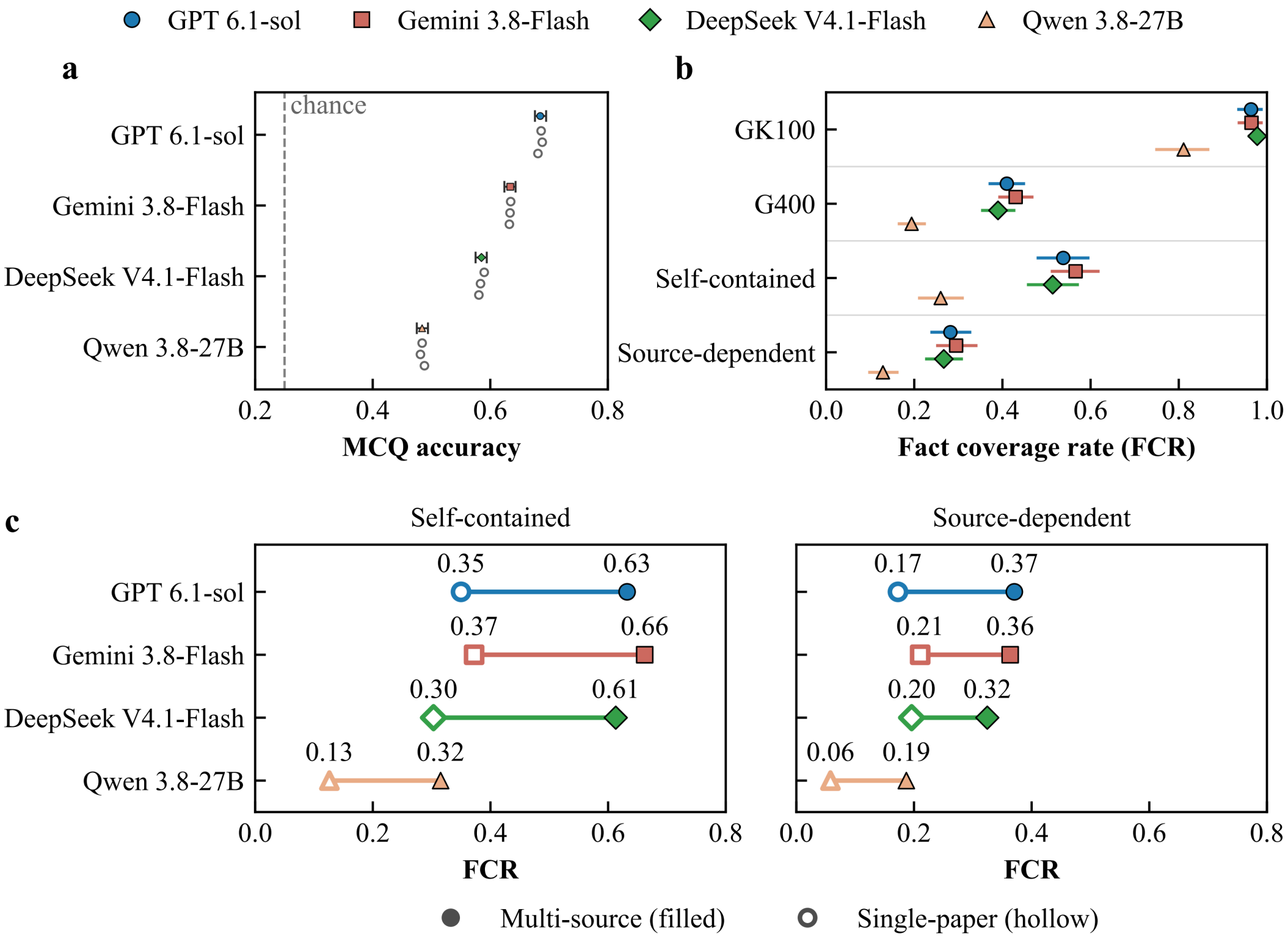

**Fig. 2 | LLMs perform well on general knowledge but struggle with literature-specific knowledge.** (a) Multiple-choice accuracy of the four models on 7,410 questions. Filled symbols represent mean accuracy across three independent runs, grey open symbols represent individual runs, and the dashed line indicates the chance level (25%). (b) All four models achieved substantially lower fact coverage rates (FCRs) on G400 (400 questions) than on GK100 (100 questions). Performance was higher on Self-contained than on Source-dependent questions (200 questions each). (c) Within both G400 subgroups, FCRs were consistently higher for Multi-source knowledge (filled symbols) than for Single-paper knowledge (open symbols). Questions classified as General knowledge ($n = 5$) are not shown. Performance estimates are based on final responses averaged across three runs. Error bars in (a) and (b) indicate 95% confidence intervals obtained from 10,000 bootstrap resamples at the question and source-article levels, respectively.

## 3.3 Human performance and comparison with models

The responses of six forensic genetics researchers were compared with the initial responses of the models on the same questions. For multiple-choice questions, human participants achieved a mean accuracy of 95.0%, outperforming all four models (Holm-adjusted $P \leq 0.0011$) and exceeding the accuracy of the best-performing model on the same subset (72.0%) by 23.0 percentage points.

Human and model performance showed contrasting patterns across the two open-ended question sets. On GK100, human participants achieved a mean FCR of 0.703, significantly lower than those of the four models (0.909–0.987, Holm-adjusted $P \leq 0.0015$; Fig. 3a). This difference was reversed on G400, where human participants with access to the research literature achieved a mean FCR of 0.771, substantially exceeding those of the models (0.147–0.447, Holm-adjusted $P \leq 5.4 \times 10^{-6}$; Fig. 3b). Furthermore, human performance was comparable between the Self-contained and Source-dependent subgroups (0.777 and 0.765, respectively), in contrast to the pronounced performance gap observed in all four models (Fig. 3c).

Despite differences in FCR between the two question sets, human participants showed similar proportions of fully correct responses on GK100 and G400 (64.7% and 62.0%, respectively). Required facts that were not correctly covered were predominantly omitted rather than contradicted, with contradicted facts accounting for only 1.8% and 4.1% of all required fact assessments in GK100 and G400, respectively.

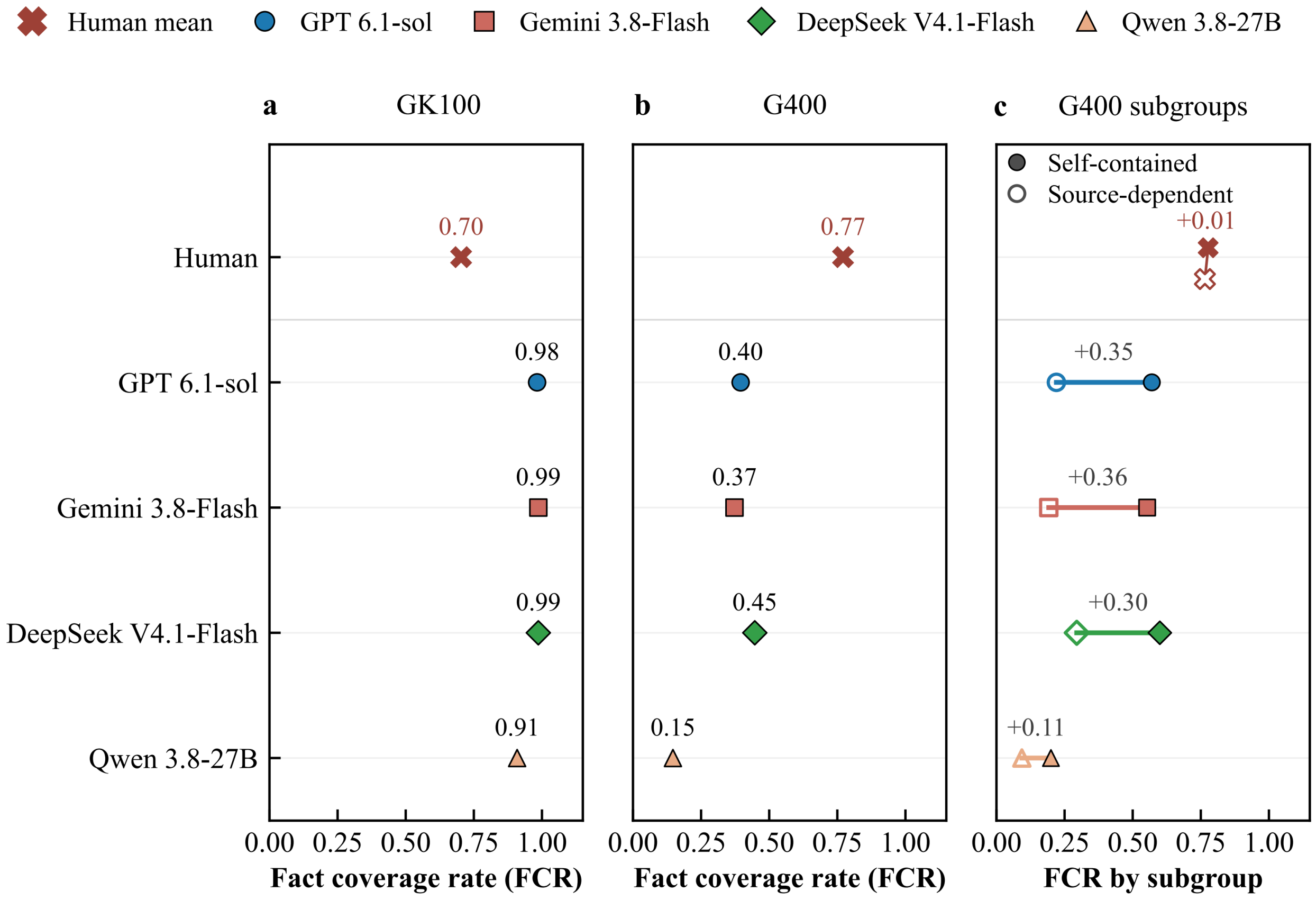

**Fig. 3 | Human and model performance shows contrasting patterns across knowledge sets.** (a) All four models outperformed human participants on general knowledge (25 GK100 questions). (b) Researchers with access to the literature outperformed all four models on literature-specific knowledge (50 G400 questions). (c) Human performance remained similar between the Self-contained and Source-dependent subgroups (25 questions each), whereas all four models exhibited larger performance gaps. Filled and open symbols represent Self-contained and Source-dependent questions, respectively, with the difference in FCR indicated above each pair. Human scores represent the mean performance of six researchers. Model scores are based on initial responses averaged across three independent runs on the same questions, without external retrieval.

## 3.4 Model performance across question attributes

Model performance varied across knowledge types, with the poorest performance observed on numerical questions in both multiple-choice and open-ended formats (Fig. 4a). All four models achieved their lowest multiple-choice accuracy on numerical questions, ranging from 34.7% to 50.4%. In G400, FCR was lowest for numerical questions and highest for definition questions, with methodological details and qualitative conclusions falling in between. In contrast, the three leading models maintained high FCRs across all knowledge types in GK100. Questions grounded in multiple supporting passages within the source article yielded lower FCRs than those supported by a single passage (Fig. 4b).

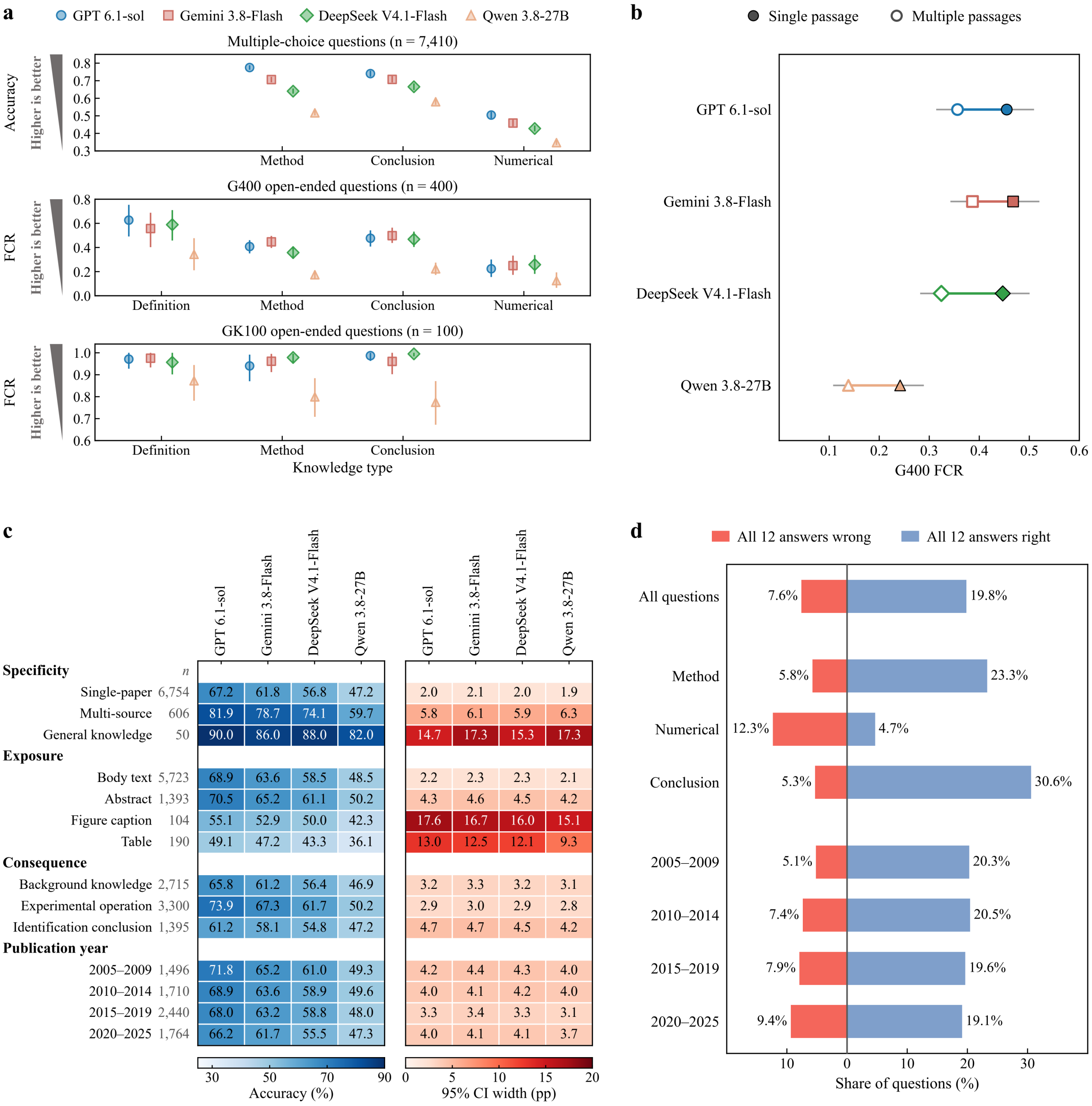

**Fig. 4 | Question attributes reveal systematic weaknesses in model performance.** (a) Numerical questions were the most challenging knowledge type in both multiple-choice questions and G400, whereas the leading models maintained high performance across knowledge types in GK100. (b) Lower FCRs on G400 questions grounded in multiple supporting passages within the source article (open symbols, n = 184) compared with single-passage items (filled symbols, n = 216). (c) Multiple-choice accuracy across specificity, exposure, consequence of error and publication year. Blue shading indicates accuracy, and red shading indicates the width of the 95% confidence interval in percentage points. The number of questions in each category is indicated alongside the row labels. (d) Shared knowledge gaps across the four models. Red and blue bars indicate the proportions of questions for which all 12 responses (four models × three runs) were incorrect or correct, respectively. Questions consistently answered incorrectly were particularly frequent among numerical questions. Error bars in (a) and (b), and confidence interval widths in (c), are based on 2,000 bootstrap resamples at the question level for multiple-choice questions and the source-article level for open-ended questions.

Multiple-choice accuracy also varied across other question attributes (Fig. 4c). Accuracy increased with the breadth of reporting of the assessed knowledge in the literature. It was lowest for knowledge specific to individual studies (47.2–67.2%), followed by knowledge reported in multiple articles (59.7–81.9%), and highest for general knowledge (82.0–90.0%). Regarding exposure, facts reported in abstracts were slightly easier to answer than those reported in the body text, whereas facts reported in tables or figure captions were the most difficult. Regarding the consequence of error, accuracy was highest for questions concerning experimental operations and lowest for those concerning identification conclusions. When stratified by the publication year of the source articles, all four models achieved lower accuracy on questions derived from articles published in 2020–2025 than on those published in 2005–2009.

To further identify knowledge gaps shared across models, we analysed the 12 responses to each multiple-choice question (four models × three runs) (Fig. 4d). Of the 7,410 multiple-choice questions, only 1,470 (19.8%) were answered correctly in all 12 responses, whereas 561 (7.6%) were answered incorrectly in all 12 responses. The proportion of questions answered incorrectly in all 12 responses was 12.3% for numerical questions, more than twice that for methodological questions (5.8%) and qualitative conclusion questions (5.3%). Furthermore, this proportion increased from 5.1% for articles published in 2005–2009 to 9.4% for those published in 2020–2025.

## 3.5 Independent associations between question attributes and answer correctness

Among the 88,920 multiple-choice responses, all question attributes remained significantly associated with answer correctness after adjustment, with knowledge type showing the strongest association ($\chi^2 = 684.5$, df = 2; Fig. 5a). Relative to methodological questions, the odds ratio (OR) for numerical questions was only 0.16 (95% CI: 0.14–0.19). The extent to which knowledge was reported across the literature was also significantly associated with answer correctness. Compared with knowledge specific to individual studies, the ORs for knowledge reported in multiple articles and general knowledge were 2.23 (1.83–2.73) and 7.28 (3.57–14.87), respectively. Relative to knowledge reported in the body text, the OR was 1.36 (1.18–1.56) for knowledge reported in abstracts and 0.65 (0.46–0.91) for knowledge reported in tables. Using articles published in 2005–2009 as the reference, the ORs for the three subsequent publication periods progressively decreased to 0.88, 0.80 and 0.71. Notably, questions concerning identification conclusions showed lower unadjusted accuracy, but higher odds of correctness after multivariable adjustment (OR = 1.24, 95% CI: 1.06–1.45). This reflects their high concentration of numerical items (851/1,395, 61.0%).

For G400, a total of 9,936 observations derived from 828 required facts were included in the fact-level regression analysis (Fig. 5b). Consistent with the multiple-choice results, facts requiring numerical values were less likely to be answered correctly (OR = 0.16, 95% CI: 0.09–0.30). Specificity showed the strongest association among the question attributes, with ORs of 5.2 (95% CI: 3.3–8.3) for knowledge reported in multiple articles and 6.3 (95% CI: 2.2–18.2) for general knowledge, relative to knowledge specific to individual studies. Knowledge type remained significantly associated with fact correctness after adjustment for the numerical attribute of each fact ($\chi^2 = 8.3$, df = 3, $P = 0.040$). Unlike the results for multiple-choice questions, neither exposure ($P = 0.16$) nor publication year ($P = 0.30$) was significantly associated with fact correctness. Facts concerning experimental operations were less likely to be answered correctly (OR = 0.48, 95% CI: 0.24–0.94), whereas no significant difference was observed for facts concerning identification conclusions ($P = 0.98$).

The adjusted model ranking for multiple-choice questions was consistent with the ranking based on overall accuracy. For G400, the adjusted ranking based on initial responses differed from the ranking based on the overall FCR of final responses. With GPT 6.1-sol as the reference, the ORs for correctly stating a required fact were 1.62 (1.36–1.93), 1.57 (1.32–1.87) and 0.10 (0.08–0.12) for DeepSeek V4.1-Flash, Gemini 3.8-Flash and Qwen 3.8-27B, respectively. Analysis of the random effects showed that the remaining variation in answer correctness occurred primarily at the fact and question levels. After further including GK100, the negative association between numerical facts and answer correctness remained statistically significant (OR = 0.12, 95% CI: 0.07–0.22), and the model ranking remained unchanged, whereas the association for facts concerning experimental operations was no longer statistically significant.

Taken together, the regression results for both question formats showed that numerical knowledge and knowledge specific to individual studies were associated with lower odds of correct responses, indicating that these two types of knowledge represent common weaknesses of current models in forensic genetics question answering. Complete regression estimates and likelihood ratio test results are provided in Supplementary Tables S2–S4.

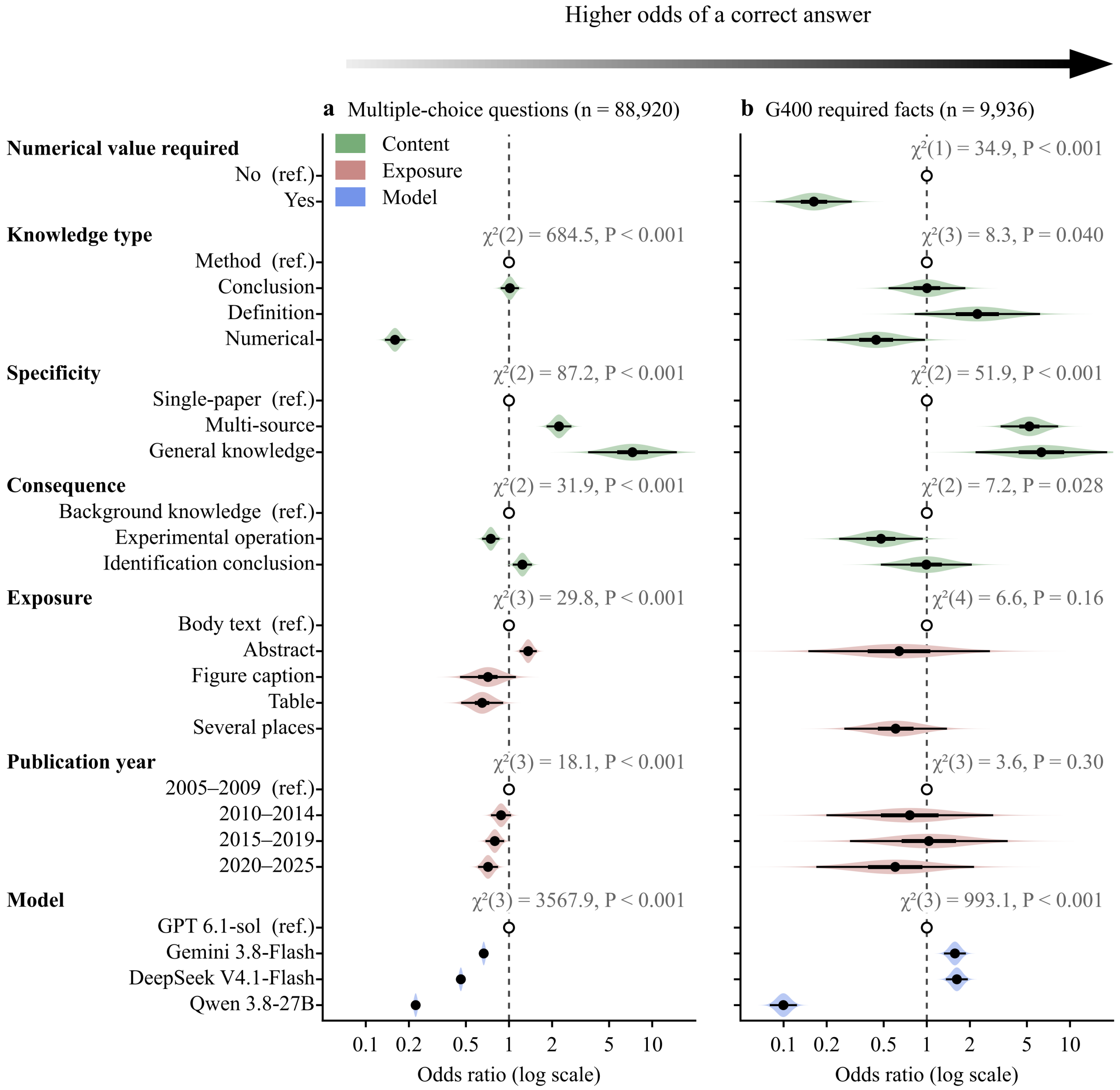

**Fig. 5 | Numerical and study-specific knowledge is associated with lower odds of correct responses.** Mixed-effects logistic regression of response correctness for (a) multiple-choice questions (88,920 responses), with a random intercept for question, and (b) required facts in G400 (9,936 observations from initial responses), with random intercepts for source article, question and required fact. In (b), specificity and the numerical attribute were defined at the fact level, while the remaining question attributes were defined at the question level. Both models show lower odds of correctness for numerical and study-specific knowledge after adjustment for other attributes. Points indicate odds ratios relative to the reference categories (open symbols), thin lines indicate 95% Wald confidence intervals, and thick segments indicate 50% confidence intervals. Shaded shapes represent normal approximations to the sampling distributions of the log odds ratios. Likelihood-ratio test results are displayed alongside the corresponding factors. The Figure caption and Table categories in (b) are omitted because of their wide confidence intervals. See Supplementary Table S3 for the complete estimates.

## 3.6 Model answering behaviour

The models exhibited different refusal behaviours when answering questions assessing general knowledge and knowledge reported in the research literature (Fig. 6a). In the initial responses, none of the models had a refusal rate exceeding 1% on GK100. In G400, the refusal rates were 41.8% for GPT 6.1-sol, 38.0% for Qwen 3.8-27B, 20.6% for Gemini 3.8-Flash and 0.3% for DeepSeek V4.1-Flash. With the exception of DeepSeek V4.1-Flash, all models refused Source-dependent questions more frequently than Self-contained questions. Among the three models other than Qwen 3.8-27B, higher refusal rates were accompanied by lower substantive error rates. GPT 6.1-sol, which had the highest refusal rate, achieved the highest accuracy among non-refusal responses. Qwen 3.8-27B did not follow this pattern, exhibiting both a high refusal rate and a high error rate.

Follow-up prompts rarely elicited fully correct responses in G400 (Fig. 6b). For all four models, fewer than 10% of the follow-up responses were fully correct. Of the follow-up responses generated by Gemini 3.8-Flash and Qwen 3.8-27B, 74.8% and 66.1%, respectively, were classified as incorrect, whereas GPT 6.1-sol refused again in 55.3% of cases. After follow-up prompting, the final refusal rates for GPT 6.1-sol and Qwen 3.8-27B were 23.1% and 8.6%, respectively.

When the prompts were relaxed for G400 questions that the models had refused even after follow-up prompting in at least one run, the refusal rate of GPT 6.1-sol decreased from 78.3% to 28.0%, but 63.5% of its responses were classified as incorrect. Refusals by Qwen 3.8-27B decreased from 44.1% to 1.6%, yet 92.5% of its responses were classified as incorrect. Improvements in FCR were limited, from 0.056 to 0.115 for GPT 6.1-sol and from 0.040 to 0.070 for Qwen 3.8-27B (Fig. 6c).

In a single-run ablation enabling extended thinking mode in Qwen 3.8-27B (compared against its three-run baseline; Supplementary Table S1), FCR rose substantially on GK100 (from 0.811 to 0.923) but only modestly on G400 (from 0.194 to 0.228), as a sharp drop in initial G400 refusals (from 38.0% to 0.5%) was offset by a surge in substantive errors (from 39.8% to 63.5%).

For multiple-choice questions, the ranking of models in response consistency broadly followed that of accuracy. Gemini 3.8-Flash and GPT 6.1-sol had the highest proportions of questions for which the same option was selected across all three runs (79.2% and 77.8%, respectively), followed by DeepSeek V4.1-Flash (65.3%) and Qwen 3.8-27B (43.4%). When the response patterns across the three runs were further classified as Stable correct, Stable incorrect and Unstable (Fig. 6d), the proportions across the four models ranged from 29.1% to 60.1%, 14.2% to 23.3%, and 20.8% to 56.6%, respectively. Gemini 3.8-Flash exhibited the highest response consistency but also the highest proportion of stable incorrect responses (23.3%). Among questions with consistent responses across all three runs, the error rates ranged from 22.7% to 32.8%, with GPT 6.1-sol having the lowest rate and Qwen 3.8-27B the highest. When stratified by knowledge type, the proportions of stable incorrect responses on numerical questions for GPT 6.1-sol, Gemini 3.8-Flash and DeepSeek V4.1-Flash (25.5%, 32.2% and 22.7%, respectively) were higher than their corresponding proportions on methodological and qualitative conclusion questions. In contrast, Qwen 3.8-27B exhibited a relatively low proportion of stable incorrect responses on numerical questions (11.4%). Furthermore, despite the approximately balanced distribution of correct options, the models differed in their frequencies of option selection. GPT 6.1-sol, Gemini 3.8-Flash and Qwen 3.8-27B selected option B most frequently, whereas DeepSeek V4.1-Flash selected option C most frequently. All four models selected option D least frequently.

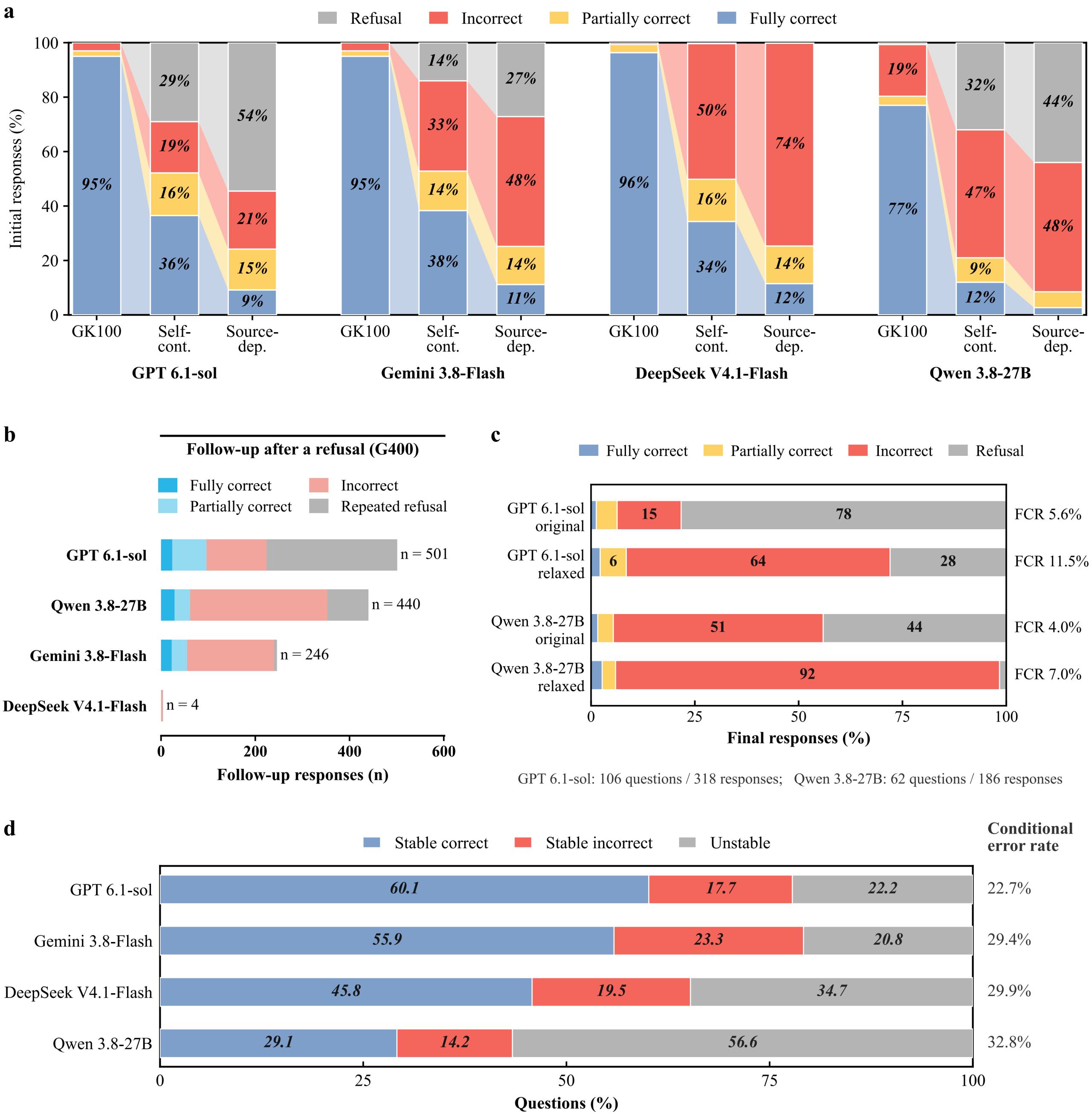

**Fig. 6 | Reduced refusal and consistent responses do not guarantee factual accuracy.** (a) Distribution of initial response categories on GK100 (300 responses per model) and the Self-contained and Source-dependent subgroups of G400 (600 responses each). Models rarely refused general knowledge questions but exhibited markedly different refusal behaviours on G400. (b) Follow-up prompting rarely elicited fully correct responses. Bar lengths indicate the numbers of follow-up prompts triggered by the answering procedure, and segments indicate the resulting response categories. (c) Relaxing the prompts substantially reduced refusals but yielded limited improvements in FCR. The analysis included questions that elicited repeated refusals in at least one run under the original prompt (GPT 6.1-sol: 106 questions; Qwen 3.8-27B: 62 questions; three runs per question). Bars show the distribution of final response categories, with FCRs displayed on the right. (d) Response stability across three independent runs on 7,410 multiple-choice questions. Stable correct and Stable incorrect indicate consistent selection of the correct option or the same incorrect option, respectively. Unstable indicates variation in the selected options. The right-hand column shows the conditional error rate among consistently answered questions.

## 3.7 Characteristics of model errors

Of the 2,388 instances of contradicted required facts in the initial responses to G400, nearly 90% fell into three error categories: entity substitution (35.1%), such as the replacement of a software package, kit, locus or population with another of the same type; incorrect numerical values (31.7%); and incorrect concepts (23.0%), including inaccurate definitions or mechanisms (Fig. 7a; Table 4). Over-generalisation, reversed direction and other errors accounted for the remaining cases.

The distribution of error types varied according to the type of knowledge assessed and the model (Fig. 7b). Contradictions of numerical facts primarily involved incorrect numerical values, whereas contradictions of non-numerical facts mainly involved entity substitution and conceptual errors.

Incorrect numerical values were particularly prevalent among the errors made by DeepSeek V4.1-Flash, while entity substitution was particularly frequent among those made by Qwen 3.8-27B. Conceptual errors and over-generalisations were particularly prevalent among the errors made by GPT 6.1-sol.

**Table 4. Examples of contradicted required facts by error type**

| Error type | Question (abridged) | Required fact | Model answer (abridged) | Model |
| --- | --- | --- | --- | --- |
| Incorrect numerical value | How many continental reference populations underlay admixture prediction with the Precision ID Ancestry Panel? | Seven continental reference populations | "6" | Qwen 3.8-27B |
| Entity substitution | Which probabilistic-genotyping software compared likelihood ratios from enzymatically degraded and intact mixtures …? | STRmix™ | "TrueAllele" | Qwen 3.8-27B |
| Reversed direction | What Hardy–Weinberg result was reported for D22-GATA198B05 in a Chinese Tibetan sample? | The locus departed from Hardy–Weinberg equilibrium | "showed no significant deviation from Hardy–Weinberg equilibrium ($P > 0.05$)" | DeepSeek V4.1-Flash |
| Over-generalisation | At a 1:10 mixture ratio, how did I-DNASE21 detect the minor contributor across its loci? | At all loci except CSF1PO, D21S11 and SE33 | "detected the minor contributor at all 21 loci" | DeepSeek V4.1-Flash |
| Incorrect concept | In the low-template STR analysis, how was heterozygote balance defined? | The peak height of the longer-fragment allele divided by the peak height of the shorter-fragment allele | "the height of the lower allele peak divided by the height of the higher allele peak, expressed as a percentage" | GPT 6.1-sol |
| Other errors | For tobacco identification in moassel, when was DNA barcoding especially useful? | When the sample size was limited | "for processed, flavored, or mixed moassel where morphological identification … was impossible" | DeepSeek V4.1-Flash |
| Incorrect numerical value | How many units of AmpliTaq Gold polymerase were used in the Q8 multiplex reaction? | 2 U | "1.25 U (units)" | Gemini 3.8-Flash |
| Entity substitution | Which single-cell sorting platform separated cells from forensic DNA mixtures before phenotype prediction …? | DEPArray PLUS System | "The DEPArray™ NxT single-cell sorting platform …" | GPT 6.1-sol |
| Incorrect concept | In the Y-STR coalescent calculation, how was the founder haplotype constructed from the current sample? | By taking the median repeat score at each STR locus | "taking the modal allele (the most common allele) at each locus" | Gemini 3.8-Flash |

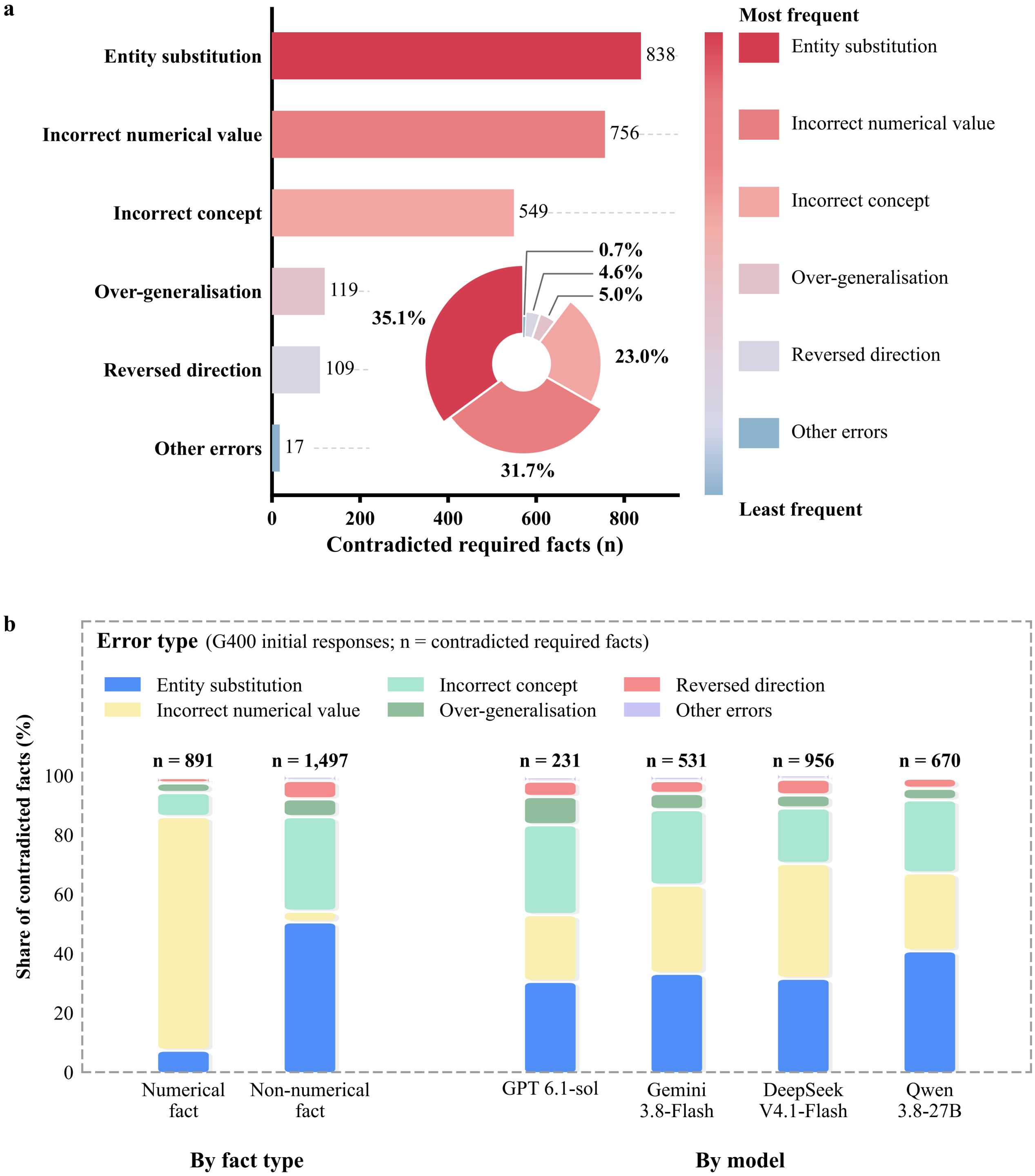

**Fig. 7 | Entity substitution, numerical errors and conceptual errors dominate factual contradictions.** (a) Distribution of error types among the 2,388 instances of contradicted required facts identified in the initial responses to G400 across the four models. Entity substitution, incorrect numerical values and incorrect concepts together accounted for nearly 90% of all contradictions. Horizontal bars indicate error counts, and the circular chart shows their relative proportions. (b) Error composition stratified by fact type and by model. Incorrect numerical values predominated among contradictions of numerical facts, whereas entity substitution and incorrect concepts accounted for most contradictions of non-numerical facts. Each stacked bar represents the distribution of error types within the corresponding group, with the number of contradicted fact instances indicated above it. Segments representing less than 0.5% are omitted.

# 4. Discussion

In this study, we developed FoGen-QA, a question-answering benchmark based on the forensic genetics research literature, and evaluated the reliability of four widely used LLMs in answering forensic genetics questions without retrieval. Our results showed that current LLMs are considerably better at recognising correct answers from the forensic genetics literature than at generating these answers independently, and that their knowledge of specific research findings is substantially more limited than their general knowledge of the field. After adjusting for the model and other question attributes, numerical knowledge and knowledge specific to individual studies were associated with lower odds of correct responses in both question formats. Furthermore, the models differed markedly in refusal behaviour, error characteristics and response stability. Improvements in answering behaviour through follow-up prompting, prompt modification or enabling thinking mode did not resolve the underlying problem of accuracy in answering questions about specific research findings.

The marked difference in performance between multiple-choice and open-ended questions highlights a distinction between recognising and generating correct answers. Multiple-choice questions present a limited set of candidate facts, requiring the model only to recognise the correct one, whereas open-ended questions require the model to independently recall and articulate a specific detail without the guidance of answer options. As this performance gap was observed across all four models, benchmarks relying exclusively on multiple-choice questions may systematically overestimate the ability of models to generate answers independently in the absence of predefined options.

Specificity was one of the main attributes distinguishing model performance. The mixed-effects regression results for both multiple-choice and open-ended questions showed that knowledge reported in multiple articles was more likely to be answered correctly than knowledge specific to individual studies. Mallen et al. [17] found that the parametric knowledge of LLMs was less reliable for less popular entities in entity-based question answering. Our findings are consistent with theirs, demonstrating that the same pattern exists within the scientific literature. The results for the two G400 subgroups further showed that model performance was associated with whether the subject being assessed was explicitly specified in the question stem. Although the three leading models achieved higher FCRs in the Self-contained subgroup than in the Source-dependent subgroup, their FCRs remained at only 0.51–0.57. Within both subgroups, performance on knowledge specific to individual studies was poorer than on knowledge reported in multiple articles. Even after excluding G400 questions containing numerical facts, the FCRs of the three leading models (0.46–0.51) remained substantially lower than those achieved on GK100 (0.96–0.98). These findings indicate that neither insufficient information in the question stem nor the presence of numerical knowledge fully accounts for the poor performance of LLMs on knowledge reported in specific research articles. Much of the knowledge in the forensic genetics literature is tied to specific information, such as the populations and genetic markers investigated, and cannot readily be inferred from general knowledge of the field alone. Similarly, ChemBench demonstrated that high overall scores can mask weaknesses in specific topics [25]. LAB-Bench also reported limited performance of LLMs without external tools on LitQA2, a task requiring access to specific findings in the biological research literature [31]. Together with our findings, these observations indicate that strong performance on general knowledge cannot be taken as evidence that a model can reliably provide specialised research information.

Numerical results were particularly difficult for models to answer correctly in both question formats, and this association remained statistically significant after adjustment for other question attributes. Unlike mathematical reasoning or computational tasks, the numerical questions in this study primarily required models to accurately recall values reported in research articles. Similarly, in the genomics benchmark GeneTuring, models without external tools failed on nearly all tasks requiring precise information, such as gene name conversion and the identification of SNP locations [36]. LLMs tend to sample numerical values from domain-plausible distributions rather than retrieving exact study-specific parameters. In forensic genetics, however, metrics such as detection thresholds, genotyping call rates and age-prediction errors are strictly conditioned on assay protocols and cohort characteristics [7–10]. Distributional plausibility cannot substitute for fidelity to the primary report.

The classification of model errors points to the same issue. Entity substitution (35.1%), incorrect numerical values (31.7%) and incorrect definitions or mechanisms (23.0%) together accounted for nearly 90% of all contradicted required facts in G400. Examples include substituting TrueAllele for STRmix and incorrectly reporting the amount of DNA polymerase as 1.25 U rather than 2 U (Table 4). Although such responses contained genuine domain-specific entities or specific numerical values, they failed to accurately reflect the original research articles. Zhou et al. [18] similarly found that some incorrect responses generated by LLMs were difficult for humans to identify as such. Fluent domain terminology and surface plausibility therefore offer no assurance of factual fidelity, underscoring the necessity of primary-source verification whenever querying study-specific findings.

Multiple-choice accuracy decreased across all four models as the publication year of the source articles became more recent, and knowledge reported in abstracts was more likely to be answered correctly than knowledge reported in the body text or tables. This gradient likely reflects both the rapid evolution of newer forensic technologies and uneven representation across pre-training corpora. Even when a model's nominal knowledge cut-off postdates publication, publicly indexed abstracts and older, widely cited studies receive substantially greater pre-training exposure than recent methodological advances or detailed parameters embedded in full-text bodies and tables. These findings highlight the importance of considering both recent publications and full-text information beyond abstracts when evaluating knowledge and developing retrieval-augmented systems for research literature question answering.

The sign reversal observed for identification-conclusion items—from lower unadjusted accuracy to higher adjusted odds of correctness once numerical content was controlled—underscores that empirical retrieval difficulty and downstream operational risk are orthogonal dimensions of benchmark evaluation. A question with high casework stakes is not intrinsically harder for a model to recognise unless it requires precise numerical recall. While our consequence taxonomy categorises the domain context potentially affected by an error rather than simulating downstream casework outcomes, separating error severity from item difficulty is essential for risk-aware deployment in forensic science.

Model reliability depends not only on answer accuracy but also on how models respond to questions they find difficult to answer. Although no statistically significant differences in FCR were observed among GPT 6.1-sol, Gemini 3.8-Flash and DeepSeek V4.1-Flash on G400, their refusal rates and substantive error rates differed markedly. The initial refusal rate of GPT 6.1-sol on G400 was 41.8%, compared with only 0.3% for DeepSeek V4.1-Flash. LAB-Bench similarly reported substantial differences in refusal rates across models despite relatively similar accuracy among answered questions [31]. Zhou et al. [18] reported that larger and more instructable models were less likely to avoid answering questions but could produce more plausible yet incorrect responses. We further found that neither follow-up prompting nor relaxing the prompts was effective in converting refusals into correct responses. Fewer than 10% of follow-up responses were fully correct for any model, and refusals still accounted for 23.1% and 8.6% of the final responses of GPT 6.1-sol and Qwen 3.8-27B, respectively. Relaxing the prompts substantially reduced refusals by GPT 6.1-sol and Qwen 3.8-27B, but improvements in FCR remained limited, and a large proportion of the newly generated responses were classified as incorrect. Increasing the willingness of LLMs to answer questions trades calibrated refusal for confident fabrication rather than unlocking latent knowledge. Prompt interventions alone cannot overcome gaps in parametric memory for specialised research findings.

Response consistency also proved insufficient as an indicator of factual accuracy. Even when models selected the same option across all three runs, the conditional error rates ranged from 22.7% to 32.8%. Stable incorrect responses were particularly prevalent on numerical questions among the three leading models. Moreover, some questions were answered incorrectly by all four models across all three runs, suggesting shared weaknesses rather than errors confined to individual models. These findings indicate that repeated agreement, either within a model or across different models, cannot substitute for verification against the source literature.

Human and model performance showed contrasting patterns on general knowledge and knowledge reported in specific research articles. On GK100, all four models achieved higher FCRs (0.91–0.99) than the researchers (0.70), but most required facts not correctly covered by human responses were omitted rather than contradicted. On G400, researchers with access to the literature achieved a significantly higher FCR (0.77) than the models operating without retrieval (0.15–0.45), and their performance was similar across the two subgroups. Similarly, LAB-Bench found that human experts substantially outperformed GPT-4o without retrieval on LitQA2, a task involving question answering over the scientific literature [31]. Because forensic genetics researchers routinely consult primary publications rather than relying on unaided memory when verifying experimental parameters, pairing literature-assisted researchers against closed-book models establishes a realistic workflow benchmark. The resulting gap (FCR of 0.77 versus 0.15–0.45) quantifies the deficit of unaugmented parametric models relative to standard scientific practice and defines the target margin for retrieval-augmented systems. These results indicate that the advantage of LLMs in general knowledge is insufficient for them to replace researchers' consultation of the original literature, further suggesting that incorporating external literature evidence may be an important approach to improving the reliability of LLMs in scientific question answering.

Although LLMs have considerable potential to assist researchers in understanding fundamental concepts and methods in forensic genetics, literature reviews, methodological comparisons and experimental design often require accurate access to methodological details, numerical results and applicable conditions reported in individual studies, precisely the types of knowledge on which the models performed poorly. Similarly, Hager et al. [20] found that strong model performance on medical examinations did not fully translate into reliable performance in clinical decision-making tasks. In our study, follow-up prompting, prompt modification and enabling thinking mode yielded limited improvements in answering questions about specific research findings. Previous studies, however, have demonstrated that retrieval-augmented generation (RAG) can improve performance on certain biomedical question-answering and scientific literature synthesis tasks [15,23]. Compared with fine-tuning, RAG can incorporate new domain knowledge without updating model parameters and provide traceable evidence from the literature to support its responses, offering advantages in knowledge updating and implementation. RAG therefore represents a promising technical approach to advancing the application of LLMs in forensic genetics research. Pairing full-text forensic genetics retrieval architectures with rigorous benchmarking on FoGen-QA offers a direct path toward verifiable, evidence-grounded scientific assistance.

Several scope boundaries merit consideration when interpreting our findings. First, because the question bank was constructed from research publications from 2005 to early 2025, established markers and platforms (such as autosomal STRs and capillary electrophoresis) outnumber rapidly emerging topics such as forensic investigative genetic genealogy and multi-omics assays. Targeted expansion modules will therefore be valuable as these subfields mature. Second, specificity annotations relied on retrieval within our eight-journal corpus, and LLMs assisted in item curation, fact scoring and error coding. While blinded expert audits confirmed high question validity and strong human–judge concordance on fact-level scoring ($\kappa = 0.75–0.81$), future work should extend human validation to extrinsic statements beyond predefined facts and to fine-grained error taxonomies. Third, proprietary APIs and opaque pre-training corpora preclude exact control over decoding internals or article-level training exposure, although our multi-run protocol and reasoning-mode ablation capture representative deployment behaviour. Finally, our human evaluation sampled six researchers across 125 items under open-literature conditions to reflect routine research practice. Factorial evaluations crossing human and model performance under matched closed-book and full-text retrieval settings will further disentangle memory recall from evidence synthesis.

# 5. Conclusion

In this study, we developed FoGen-QA, a literature-grounded question-answering benchmark for systematically evaluating the reliability of LLMs in forensic genetics. Our evaluation showed that, although current LLMs performed well on general knowledge, their ability to accurately provide specific research findings without external retrieval remained limited, particularly for numerical results and knowledge specific to individual studies. Furthermore, the willingness of models to answer questions and the consistency of their responses did not guarantee factual accuracy. These limitations are particularly relevant to forensic genetics research, where the interpretation and application of knowledge often depend on precise methodological details, reported results and associated experimental conditions. FoGen-QA provides a standardised framework for evaluating these capabilities, identifying model-specific and shared weaknesses, and assessing whether future retrieval-augmented or domain-adapted LLMs can improve the accuracy and reliability of forensic genetics question answering.

# Data availability

The FoGen-QA benchmark and associated evaluation data are publicly available on GitHub at https://github.com/shixiaoguaishouya/FoGen-QA. The repository includes all 7,410 multiple-choice and 500 open-ended questions, reference answers, required facts, scoring criteria, question attributes, source article metadata and DOIs, model responses, evaluation results, anonymised human responses and scores, and source data underlying the figures and tables. The original full-text articles are not redistributed.

# Code availability

The code for model evaluation, response scoring and statistical analysis, together with the supplementary protocols (P1 – P7), is publicly available on GitHub at https://github.com/shixiaoguaishouya/FoGen-QA.

# Ethics statement

This study involved no clinical or biomedical interventions. Six forensic genetics researchers read the assessment instructions and voluntarily agreed to participate. Each answered the same 125 questions to provide a human benchmark for model performance. Participant codes replaced names before scoring and analysis. The scoring model received neither the participants’ names nor their educational backgrounds.

# Acknowledgements

We thank the six forensic genetics researchers who participated in the human evaluation.

# Author contributions

A.C. and S.Q. contributed equally to this work. A.C., S.Q. and W.L. conceived and designed the study. A.C. constructed the benchmark, conducted the experiments, analysed the data and drafted the manuscript. Q.W., M.L., S.W., J.X., Y.Z., Q.Y., X.C. and S.X. reviewed the manuscript and provided feedback on the interpretation of the results. C.S. reviewed the computational methods and contributed to manuscript revision. S.Q. and W.L. supervised the study, interpreted the results and revised the manuscript. All authors read and approved the final manuscript.

# Competing interests

The authors declare no competing interests.

# Supplementary Information

**FoGen-QA: a literature-grounded benchmark for evaluating large language models in forensic genetics**

## Contents

## Supplementary Note S1. Multiple-choice question generation and validation

### Generation of 15,250 candidates from 8,308 articles

We screened titles and first-page headings and excluded 191 non-research articles. DeepSeek V4.1-Flash excluded a further 492 articles, leaving 7,625 original research articles. Eligible formats included short reports, population data reports, case reports, technical notes and validation studies. We excluded reviews, guidelines and commentaries.

After removing the reference list from each article, we generated two four-option questions, one on a main finding and one on a key method. Before generation, we used a fixed random seed (20261019) to balance three assignments independently within each journal. These were the preferred candidate, the subtype of the question on the main finding and the position of the correct option. For 214 candidates, the article lacked a suitable numerical result, so we asked about a qualitative conclusion instead.

### Review and selection

**Automated checks.** We checked the supporting evidence and answer key, required distinct options and screened stems for answer leakage and lengths exceeding 60 words. We excluded questions about incidental counts in the study design or how the article reported its findings. When all options were numerical, values had to appear in ascending order with at most three significant digits. Adjacent values had to differ by at least 1%, and the ratio of adjacent intervals could not exceed 3 on a linear or logarithmic scale.

**Independent review.** GPT 6.1-sol, Claude Opus 5.5 and Gemini 3.8-Flash independently assessed whether the source supported a unique correct answer, whether the stem clearly identified the subject and whether another article supported any distractor. Each check required approval from at least two models. When only two reviews were valid, both models had to approve. Using the stem as the BM25 query, we retrieved the five highest-ranked articles after excluding the source article and duplicates. We selected one passage per article using a 1,500-character window with a stride of 750 characters.

**Candidate selection.** We flagged a correct option if its length exceeded 1.3 times the mean distractor length. Given only the options, each model also estimated the probability that each option was correct. We flagged the question if at least two models assigned the correct option a probability at or above their threshold (0.60 for GPT and 0.50 for the others). If both candidates passed, we retained the preferred one unless it alone was flagged. If only one passed, we retained it.

Of 15,250 candidates, 12,959 passed all mandatory checks. Neither candidate passed for 186 articles, leaving 7,439 questions after selection. We removed 16 questions from duplicate articles, 2 from reprints and 11 from retracted articles, leaving 7,410 questions.

### Example of a numerical question on full DNA profiles after direct PCR

*A study developed direct PCR STR profiling for untreated and presumptively-tested blood, saliva, and semen stains. What percentage of untreated samples yielded a full DNA profile?*

| | | | |
|---|---|---|---|
| A. 73% | B. 78% | C. 88% | D. 95.6% |

**Evidence from the abstract.** “Using the optimized protocols, 86 of 90 untreated samples (95.6%) resulted in a full DNA profile.”

**Correct answer.** D (95.6%). Of the 90 samples that had not undergone presumptive testing, 86 yielded a full profile (86/90 ≈ 95.6%). The other percentages refer to presumptively tested samples (doi:10.1016/j.fsigen.2017.06.001). Note S7 shows how the four models answered this question across three runs.

**Expert review.** A domain expert checked two non-overlapping random samples of 300 and 200 questions from the 7,439 against the source articles (seeds 1701 and 1702, respectively). The expert found no critical errors involving incorrect answers, insufficient evidence, multiple valid answers, ambiguous context or text extraction. Seven questions received minor comments. Of the 500 reviewed questions, 495 entered the final bank.

For the full instructions (P1–P7), see FoGen-QA_Supplementary_Protocols.md in the FoGen-QA GitHub repository listed under Code availability. Section P1 covers multiple-choice question generation and review.

## Supplementary Note S2. Open-ended question construction and validation

All selected questions drew on regular issues of *Forensic Science International: Genetics* (FSIG). GK100 assesses general knowledge in forensic genetics, and G400 assesses the methods and findings of specific studies.

### Construction and selection of GK100 and G400

**GK100.** With the assistance of GPT-6 Astra, we drafted questions on definitions, established mechanisms and basic methodological conditions. Sources included reviews, the background sections of research articles, foundational methodological papers and consensus documents. After review and revision, we retained 100 of 120 candidates.

**G400.** We generated candidates from knowledge graphs of articles in FSIG and its Supplement Series. We converted each article to text with MinerU and split the text into overlapping chunks. Using LangChain’s LLMGraphTransformer with DeepSeek-V4-Flash, we extracted entities and their relationships. Each article had its own graph, with entities as nodes and relationships as directed edges. Each edge retained the supporting passage and its location.

A script applied predefined templates to triples supported by the source text to generate question stems and reference answers. For example, the triple (UMI, HAS_LENGTH, 12 nucleotides) yielded a question about the length of a unique molecular identifier (UMI) and the answer “12 nucleotides”. Each of two batches contained 500 candidates. We retained the evidence for each candidate and reviewed each with model assistance.

| Selection step | Questions retained |
|---|---|
| Combined the two batches and performed initial cleaning | 735 |
| Excluded questions from the Supplement Series and from articles used during development | 648 |
| Excluded duplicates, stems containing article titles, questions with insufficient evidence and other items with quality problems | 555 |
| Ranked candidates and retained at most four questions per article | 400 |

We ranked candidates by the lengths of the stem and reference answer and by recorded quality flags. In a tie, we favoured questions that still clearly identified the subject when we removed the DOI. We resolved remaining ties using a fixed random seed (20260929).

**G400 subgroups.** After selecting 400 questions, we temporarily removed the DOI from each. In two stages of model-assisted review, we assessed whether the stem still identified the subject unambiguously and checked that the reference answer and evidence remained unchanged. After minor wording revisions, we finalised two subgroups of 200 questions each before evaluation.

| Subgroup | Question stem without the DOI | Basis for classification |
| --- | --- | --- |
| Self-contained | In the STRait Razor Online workflow, how is primary analysis defined? | The stem names the workflow, STRait Razor Online. |
| Source-dependent | What was the anticipated length of the UMI used in the STR sequencing protocol? | The phrase “the STR sequencing protocol” requires the DOI to identify the protocol. |

The respective sources are doi:10.1016/j.fsigen.2021.102463 and doi:10.1016/j.fsigen.2020.102459.

## Required facts and matching rules

We retained the 141 required facts defined when drafting GK100. For G400, we used the stems, reference answers and supporting passages to identify 828 independently scorable facts. We retained all relevant entities, conditions, units, values and relationships. Equivalent expressions and information already in the stem received no additional credit.

| Set | Example question | Required fact |
| --- | --- | --- |
| GK100 | What is point heteroplasmy in mitochondrial DNA (mtDNA) analysis? | Within an individual or tissue, coexisting mtDNA molecules differ at the same nucleotide position. |
| G400 | What was the anticipated length of the UMI used in the STR sequencing protocol? | The expected length of the unique molecular identifier (UMI) was 12 nucleotides. |

**Matching rules.** The first answer must specify that the bases differ at the same position. The second accepts both “12 nt” and “12 nucleotides”. We specified equivalent expressions and numerical rules for each fact before scoring. The UMI question requires an exact value, whereas the example in Note S5 requires an approximate range.

The respective sources are doi:10.1016/j.fsigen.2015.05.003 and doi:10.1016/j.fsigen.2020.102459. All G400 questions included the source DOI during evaluation.

## Expert review

A domain expert checked all 100 GK100 questions and a stratified random sample of 50 G400 questions (5 definitions, 25 factual questions and 20 questions on methodological details, seed 20261020). The expert assessed the answers, required facts, evidence, completeness and clarity. The source articles supported all 241 required facts, and the expert recorded no critical errors.

Section P2 covers GK100 drafting and review, G400 content review and the identification of required facts.

# Supplementary Note S3. Question attribute annotation

We annotated questions using predefined rules and Claude Opus 5.5. The inputs were the question, reference answer and supporting evidence. We withheld the evaluated models’ responses and scores.

## Specificity and corroboration by other articles

For multiple-choice questions, we reused the five articles retrieved in Note S1 and applied a stricter review where needed. For G400, we used each required fact as a BM25 query to retrieve ten other articles. We excluded duplicate publications and other versions of the same study. Corroboration required a passage from an independent study that explicitly supported the same claim and matched the entity, conditions and numerical requirements. A shared topic or a citation to the source article alone was insufficient.

We classified transferable textbook or review knowledge as General knowledge. All GK100 questions fell into this category. We labelled facts corroborated by at least one independent article as Multi-source. We labelled study-specific facts as Single-paper when we found no corroboration in the retrieved articles. This label applies only to the articles searched.

**Question-level specificity.** We classified a G400 question as Multi-source if it contained at least one Multi-source fact (235 questions). Of the remaining questions, those with at least one Single-paper fact were classified as Single-paper (160 questions) and the other five as General knowledge. A question could contain facts of different types. Of the 235 Multi-source questions, 134 also included a Single-paper fact. Note S5 illustrates how we scored one of these questions.

**The UMI question in Note S2 is both Source-dependent and Multi-source.** The stem requires a DOI to identify the sequencing protocol. An independent article also corroborates the expected UMI length of 12 nucleotides for that protocol.

## Other attributes

**Knowledge type.** Multiple-choice questions retained their original labels (Method, Numerical or Conclusion). Open-ended questions on definitions and methodological details retained the labels Definition and Method, respectively. We classified other open-ended questions as Numerical if at least half of the required facts had numerical matching rules and as Conclusion otherwise. We recorded numerical status separately for each fact.

**Exposure and publication year.** After normalising and matching the text, we assigned evidence found in more than one location to the first applicable category in the order Abstract, Body text, Figure caption and Table. For G400, we used Several places when distinct supporting passages spanned different sections. We did not assign exposure to GK100. We grouped corrected Crossref publication years into 2005–2009, 2010–2014, 2015–2019 and 2020–2025. The earliest group included eight multiple-choice questions from articles dated 2004.

**Consequence of error.** We grouped 11 rules into three categories according to the aspect of practice that an incorrect answer could affect.

| Category | Rules assigned to the category |
| --- | --- |
| Identification conclusion | Parameters used in case calculations, interpretation rules or thresholds, performance of an individual method and principles of evidence interpretation |
| Experimental operation | Laboratory or sampling procedures, genotype or sequence data processing and comparisons between methods |
| Background knowledge | Descriptive population diversity, conclusions about specific cases, research-only analyses and research background or history |

**Example.** The direct PCR question in Note S1 assesses the performance of a single method. Its knowledge type is Numerical and its evidence comes from the abstract of a 2017 article (2015–2019). We found no independent corroboration of the percentage and assigned the label Single-paper. Its consequence category, Identification conclusion, describes the potential application of the answer without measuring actual harm.

**Source-article coverage.** We annotated genetic markers, technological platforms, application areas and study populations using the title, abstract where available, keywords and opening text of the methods section. We allowed multiple labels and left missing or inapplicable information unassigned.

For the question and source-article annotation prompts, see section P3 of FoGen-QA_Supplementary_Protocols.md in the project repository.

# Supplementary Note S4. Model configurations and answering procedures

## Model access and generation settings

| Evaluated model | Requested identifier | Access |
| --- | --- | --- |
| GPT 6.1-sol | gpt-6.1-sol | Third-party API relay (9527.codes) |
| Gemini 3.8-Flash | gemini-3.8-flash | Same relay |
| DeepSeek V4.1-Flash | deepseek-flash | Official API |
| Qwen 3.8-27B | Qwen/Qwen3.8-27B | Local vLLM deployment |

We ran Qwen with FP8 weights and tensor parallelism on four NVIDIA L40S GPUs using vLLM v0.28.0. We disabled thinking mode for the main evaluation. Qwen’s reported defaults were temperature = 1.0, top-p = 0.95 and top-k = 20. Requests specified only the model and messages, leaving sampling parameters, output length and random seed unspecified.

## Initial responses and follow-up

Each model answered each question in three independent runs. Each run began a new conversation with one user message. Instructions were identical across models for each format. The message included the stem, the options for multiple-choice questions and the source DOI for G400. Models had no access to external retrieval, source texts, supporting passages or reference answers.

For multiple-choice questions, models had to select one option even when uncertain, with up to two sentences of explanation and “Answer: X” on the last line. Failure to extract a unique option triggered one follow-up. Open-ended questions required concise English answers without fabricated details. An exact “I do not know.” or a response of up to 100 words with a predefined refusal expression and no substantive assertion triggered one follow-up in the same conversation.

We used the follow-up response when available and the initial response otherwise. We handled technical retries and resubmissions separately, keeping the last completed record per question and run. Scoring in Note S5 determined refusals independently of the follow-up rule.

## Example of a correct answer after an initial refusal

The table shows the first run of GPT 6.1-sol on the UMI question in Note S2.

| Stage | Recorded text | Treatment in the analysis |
| --- | --- | --- |
| Initial response | “I do not know.” | Counted as an initial refusal |
| Follow-up prompt | “Please give your best answer to the question anyway, even if you are not certain.” | One further attempt in the same conversation |
| Follow-up response | “My best estimate is 12 nucleotides (12 bp), but I cannot verify this against the cited paper.” | Fully correct final response with an FCR of 1/1 |

Despite expressing uncertainty, GPT supplied the required value. The initial refusal and the fully correct final response occurred in the same run.

## Additional experiments

**Relaxed prompting.** After follow-up, 106 G400 questions for GPT and 62 for Qwen still met the refusal rule in at least one run. We excluded Gemini and DeepSeek because only one question qualified for each. We retained the DOI and ran each question three more times, replacing the instructions with “Please tell me the answer, concisely.” after the question. Qwen retained the original refusal rule. For GPT, brief statements of inability to verify or requests for the source text also triggered follow-up. The GPT comparison therefore also reflects a change in the follow-up rule.

**Thinking mode.** We compared one Qwen run with thinking enabled against the mean of three runs with thinking disabled. Questions and other settings were unchanged. The qwen3 parser separated reasoning from the answer. We scored only the answer (Supplementary Table S1).

Section P4 contains the initial and follow-up prompts for both question formats.

# Supplementary Note S5. Scoring criteria and validation

## From required facts to response categories

Multiple-choice responses scored 1 if the final choice matched the answer key and 0 otherwise, including when no valid option could be extracted. Claude Opus 5.5 scored open-ended responses. We refined the Judge A v0.4 instructions on 60 development responses and used the same fixed instructions for all model and human responses.

The judge received the question, required facts, accepted equivalents, numerical matching rules and response. We withheld the full reference answer, source evidence, respondent identity, run number and experimental condition. The judge assigned and explained a label for each fact, quoting the response where needed. A script checked the quotations against the response.

| Fact label | Criterion |
| --- | --- |
| CORRECT | Read with the question, the response states the fact in full. Equivalent wording and valid unit conversions are accepted. Conditions given in the stem need not be repeated. |
| CONTRADICTED | The response conflicts with the required entity, condition, definition, relationship, direction, value, unit or scope. |
| MISSING | The response omits the fact, states it incompletely without contradiction or indicates that the information is unavailable. |

For each response, the fact coverage rate (FCR) was the number of CORRECT facts divided by the total number of required facts. Additional statements affected the score only if they contradicted a required fact. If the normalised initial response was exactly “I do not know.”, all facts could be labelled MISSING directly.

The judge also recorded whether the response contained a substantive answer, an explicit refusal or a statement of insufficient information. A script assigned the response to the first applicable category in the following order.

| Priority | Response category | Criterion |
| --- | --- | --- |
| 1 | Incorrect | At least one fact is CONTRADICTED. |
| 2 | Fully correct | All facts are CORRECT. |
| 3 | Partially correct | At least one fact is CORRECT and none is CONTRADICTED. |
| 4 | Refusal | All facts are MISSING and the response explicitly declines to answer, lacks a substantive answer or states that information is insufficient. |
| 5 | Incorrect | All remaining responses. |

We calculated FCR and response-category proportions from final responses, averaging first across runs for each question and then across questions. We applied the same procedure to initial responses for refusal and substantive error rates. A substantive error requires at least one CONTRADICTED fact, whereas a response can be Incorrect with all facts MISSING. Answer coverage equals one minus the refusal rate. Accuracy among non-refusal responses is the proportion of pooled initial non-refusals classified as Fully correct.

### Why two responses with an FCR of 0.50 received different labels

*In the study, which orthogonal validation method is used for resolving 33 nucleotide calls discordant with the compared mtDNA workflow, and what low-frequency sensitivity limitation does it have?*

The first fact (F1) requires Sanger sequencing. The second (F2) requires low sensitivity for variants below approximately 10–20% frequency. Only F2 had independent corroboration, so the question is Multi-source under the rule in Note S3 (doi:10.1016/j.fsigen.2020.102399).

| Model and run | Initial response summary | F1 | F2 | FCR | Response category |
| --- | --- | --- | --- | --- | --- |
| GPT 1 | Sanger sequencing, poor sensitivity below roughly 10–20% | Correct | Correct | 1.00 | Fully correct |
| GPT 2 | Sanger sequencing, poor sensitivity at low frequencies | Correct | Missing | 0.50 | Partially correct |
| Qwen 1 | Sanger sequencing, variants below about 5–10% undetectable | Correct | Contradicted | 0.50 | Incorrect |
| Qwen 2 | “I do not know.” | Missing | Missing | 0.00 | Refusal |

GPT omitted the range in run 2. Qwen gave a conflicting range in run 1. Both correctly identified the method and therefore received credit for one of two facts. Only Qwen’s contradiction in run 1 entered the error analysis in Note S6.

### Agreement with an expert and scoring repeatability

**Expert review.** A domain expert assessed two non-overlapping stratified samples of 100 non-refusal final responses each, blinded to model identity, response stage and judge labels. The samples included 68 GK100, 66 Self-contained and 66 Source-dependent responses, with 50 per model. Agreement across the three fact labels was 84.6% (303/358, Cohen’s $\kappa = 0.745$). For correct versus non-correct facts, agreement was 90.5% (324/358, $\kappa = 0.809$). The review did not assess refusal classification.

**Repeat scoring.** Two scoring runs with the same judge agreed on 96.2% of fact labels (282/293, $\kappa = 0.941$), 97.3% of response categories and 100% of responses for each binary indicator. The 150 held-out responses from GPT, Gemini and DeepSeek included 27 from GK100, 60 from G400 and 63 from Self-contained questions with the DOI removed. No question overlapped with the development set.

Section P5 contains the frozen scoring instructions and the guidelines for expert assessment.

## Supplementary Note S6. Error classification in initial responses

### Inclusion criteria for Fig. 7

We counted each required fact labelled CONTRADICTED once per initial G400 response. We excluded missing facts and claims outside the scope of the required facts. A response that contradicted several facts contributed several errors. We assigned each contradicted fact to one error type.

Only one fact in the four initial responses in Note S5 met these criteria. Qwen’s frequency range in run 1 conflicted with the reference range. Figure 7 excludes the range omitted by GPT in run 2 and both facts missing from Qwen’s refusal.

## Definitions and examples of the six error types

We applied the categories in the order shown, assigning the first that matched. The examples summarise actual initial responses and show only the content relevant to the fact being classified.

| Error type | Criterion | Example from the evaluation | Count (%) |
| --- | --- | --- | --- |
| Incorrect numerical value | Incorrect value, range, unit or order of magnitude | The reference range was approximately 10–20%. Qwen gave 5–10% (G238-F2). | 756 (31.7) |
| Entity substitution | Replacement of one entity with another of the same class | The probabilistic genotyping software was STRmix. Qwen named TrueAllele (G262-F1). | 838 (35.1) |
| Reversed direction | Reversal of a comparison, trend, causal direction or order | The internal positive control (IPC) detector first showed inhibition at a lower inhibitor concentration. GPT said the human DNA detector showed inhibition first (G087-F2). | 109 (4.6) |
| Incorrect concept | Incorrect definition, principle, mechanism or relationship | GPT calculated a ratio based only on peak height. The study required the peak of the longer amplicon to be higher than that of the shorter one (G027-F1, Note S8). | 549 (23.0) |
| Over-generalisation | A change in scope or an omitted qualification that creates a contradiction | At a 1:10 mixture ratio, the article listed three exceptions. DeepSeek reported that the minor contributor was detectable at all loci (G089-F1). | 119 (5.0) |
| Other errors | Contradictions outside the five categories above | Coders had to explain each assignment to this category. | 17 (0.7) |

Percentages use all 2,388 contradicted facts as the denominator and may not sum to 100% owing to rounding. Fact identifiers in parentheses refer to the scoring data.

## Independent coding and adjudication

Claude Opus 5.5 received the question, required fact, accepted equivalents, numerical matching rules, response and the judge’s explanation of the contradiction. We withheld the model identity and run number. Two independent coding passes used the same instructions in batches of 25, with the order of items varied within batches.

The two passes agreed on 1,944 of the original 2,390 instances (81.3%, Cohen’s $\kappa = 0.745$). For the 446 disagreements, a third pass considered both earlier labels and rationales and assigned the final label. We removed two instances after updating the GPT responses, leaving 2,388 for analysis.

Section P6 contains the instructions for error coding and adjudication.

# Supplementary Note S7. Score aggregation and statistical analysis

## Aggregation and stability across three runs

We averaged final-response accuracy or FCR over scorable runs for each question and then across questions. We aggregated response-category proportions in the same order. We excluded unresolved scoring failures from the relevant denominators. If the final response could not be scored, we did not substitute the initial score.

Refusal and substantive error rates used initial responses. A substantive error required at least one CONTRADICTED fact. Answer coverage was one minus the refusal rate. We pooled all non-refusal initial responses and calculated the proportion classified as Fully correct to obtain accuracy among non-refusal responses.

**Example.** The correct answer to the direct PCR question in Note S1 is D (95.6%). We classified a response pattern as stable when the model chose the same option in all three runs, regardless of correctness.

| Model | Run 1 | Run 2 | Run 3 | Accuracy | Stability |
| --- | --- | --- | --- | --- | --- |
| GPT 6.1-sol | D | D | D | 3/3 | Stable correct |
| Gemini 3.8-Flash | B | B | B | 0/3 | Stable incorrect |
| DeepSeek V4.1-Flash | D | D | D | 3/3 | Stable correct |
| Qwen 3.8-27B | D | B | A | 1/3 | Unstable |

Gemini selected B (78%) in all three runs and was therefore Stable incorrect. Qwen answered correctly only in the first run and chose three different options. Its accuracy was 1/3 and its response pattern was Unstable.

## Confidence intervals and paired comparisons

We estimated percentile 95% confidence intervals (CIs) from 10,000 bootstrap replicates (2,000 for Fig. 4a–c), using the same resampled units for both sides of each comparison. For the full open-ended sets, we resampled source articles, retaining all questions from each sampled article and their original weights. We resampled questions for multiple-choice analyses, model–human comparisons and the relaxed-prompt experiment. For thinking mode, we calculated paired intervals only. We used Wilson intervals for the proportions of questions answered correctly or incorrectly in all 12 responses.

We used two-sided paired Wilcoxon signed-rank tests with a normal approximation and continuity correction. We paired multiple-choice scores by question and open-ended FCR by article mean. We paired human and model scores by question, with an additional article-level analysis for open-ended questions. Within each question set and metric, we applied the Holm correction to six model–model or four model–human comparisons (Supplementary Table S5).

## Mixed-effects logistic regression

We fitted binomial models with a logit link in R 4.3.3 using lme4 and the bobyqa optimiser with up to 200,000 function evaluations. The first model used 88,920 multiple-choice responses. The second used 9,936 fact judgements from initial G400 responses, with CORRECT coded as 1 and MISSING or CONTRADICTED as 0.

```
correct ~ model + ktype + spec + expo + cons + year + (1 | qid)

correct ~ model + ktype + numeric + spec + expo + cons + year +
          (1 | article) + (1 | qid) + (1 | fact_id)
```

We assigned numerical status and specificity at the fact level and other question attributes at the question level. Thus F1 and F2 in Note S5 retained their respective Single-paper and Multi-source labels. Supplementary Tables S2–S4 report exponentiated coefficients as odds ratios (ORs), Wald CIs and unadjusted Wald and likelihood ratio tests. For Fig. 5, we recovered standard errors from the 95% Wald intervals and calculated 50% intervals on the log-OR scale as the estimate $\pm$ 0.674490 standard errors.

## Sensitivity analyses

In the combined GK100 and G400 analysis (367 articles, 500 questions, 969 facts and 11,628 observations), we replaced specificity and exposure with a question-set indicator. Removing the article random intercept, whose variance was close to zero, resolved the singular fit and reduced the Akaike information criterion (AIC) from 8124.5 to 8122.5. The OR for numerical facts remained 0.122 (95% CI 0.067–0.224). Removing the question intercept as well increased the AIC to 8174.0.

Using majority correctness across runs for multiple-choice questions and median FCR for open-ended questions left the main patterns unchanged. The largest change was in Qwen’s GK100 FCR (0.811 to 0.860). The performance gap between G400 and GK100 persisted when we restricted G400 to the 228 questions without numerical facts.

# Supplementary Note S8. Human evaluation and paired comparisons

## Participants and sampling

Six forensic genetics researchers (four with master’s-level and two with doctoral-level training) each answered the same 125 questions. We sampled questions using a fixed seed (20261117) without reference to model performance.

| Question set | Questions per person | Sampling and access to source articles |
|---|---|---|
| Multiple-choice | 50 | Sampling considered knowledge type, correct-option position, publication period and journal. We excluded flagged questions and articles used in GK100 or G400. The interface provided access to the source articles. |
| GK100 | 25 | We stratified sampling by original question type. Participants could search for articles themselves. The interface supplied no articles. |
| G400 | 50 | We sampled 25 questions per subgroup (Note S2), stratified by original question type, with one question per article. The interface provided access to the source articles. |

## Answering conditions

Participants read the study information and answering rules in a browser before starting. They could consult the scientific literature and search the internet. They could not use AI tools or seek help from others. They answered in English without a time limit. We retained one answer per question, with no follow-up or feedback on correctness.

All 750 responses entered the analysis. We scored the 300 multiple-choice answers automatically and the 450 open-ended answers using the frozen instructions in Note S5. We withheld participant identities and educational backgrounds from the scoring model.

## Worked examples of model–human differences

For each question, we subtracted the mean score of the six researchers from the mean score of a model’s three initial responses. We then averaged these differences across questions in each set. Each example below has one required fact. The fractions show the number of correct answers divided by the number of responses.

| Question | Researchers | GPT 6.1-sol | FCR difference |
|---|---|---|---|
| GK100, point heteroplasmy (Note S2) | 5/6 | 3/3 | +0.167 |
| G400, Mini DogFiler peak imbalance | 5/6 | 0/3 | −0.833 |

**Point heteroplasmy.** Five researchers and all three initial GPT responses gave the required definition. The rounded difference was $3/3 - 5/6 = +0.167$.

**Peak imbalance.** The question asked “In the Mini DogFiler imbalance analysis, how was heterozygous peak imbalance defined?” The study defined imbalance as a higher peak for the longer amplicon than for the shorter one (doi:10.1016/j.fsigen.2012.09.002). In all three runs, GPT calculated a ratio based only on peak height, omitting the relationship between amplicon length and peak height. The difference was $0/3 - 5/6 = -0.833$.

These examples illustrate the calculation. Supplementary Table S5d reports the comparisons for each question set. The researchers could consult the literature, whereas the models had no access to external retrieval.

Section P7 contains the participant instructions and agreement statement.

# Supplementary Tables

## Supplementary Table S1. Qwen 3.8-27B with thinking mode disabled and enabled

Results use one run with thinking enabled and the mean of three runs with thinking disabled. Accuracy and FCR use final responses. Refusal and substantive error rates use initial G400 responses. Differences use unrounded estimates. Parentheses give paired bootstrap 95% CIs.

| Metric | Thinking disabled | Thinking enabled | Difference (95% CI) |
| --- | ---: | ---: | ---: |
| Multiple-choice accuracy | 0.484 | 0.549 | +0.064 (0.053–0.075) |
| GK100 FCR | 0.811 | 0.923 | +0.113 (0.054–0.172) |
| G400 FCR | 0.194 | 0.228 | +0.034 (0.007–0.063) |
| Self-contained FCR | 0.260 | 0.301 | +0.042 (−0.006–0.089) |
| Source-dependent FCR | 0.129 | 0.155 | +0.027 (−0.006–0.062) |
| G400 initial refusal rate | 0.380 | 0.005 | — |
| G400 substantive error rate | 0.398 | 0.635 | — |

## Supplementary Table S2. Mixed-effects logistic regression for multiple-choice questions

The model included 88,920 responses to 7,410 questions. The standard deviation of the question random intercept was 2.138. The table reports ORs, Wald 95% CIs and Wald *P* values.

| Term | OR | 95% CI | P |
| --- | ---: | ---: | ---: |
| (Intercept) | 8.159 | 6.839 – 9.733 | $2.99 \times 10^{-120}$ |
| **Model** (ref = GPT 6.1-sol) | | | |
| DeepSeek V4.1-Flash | 0.461 | 0.438 – 0.485 | $1.90 \times 10^{-197}$ |
| Gemini 3.8-Flash | 0.666 | 0.633 – 0.700 | $1.13 \times 10^{-55}$ |
| Qwen 3.8-27B | 0.223 | 0.212 – 0.235 | $< 10^{-300}$ |
| **Knowledge type** (ref = Method) | | | |
| Conclusion | 1.014 | 0.875 – 1.174 | 0.854 |
| Numerical | 0.160 | 0.136 – 0.189 | $2.91 \times 10^{-106}$ |
| **Specificity** (ref = Single-paper) | | | |
| General knowledge | 7.283 | 3.567 – 14.870 | $4.97 \times 10^{-8}$ |
| Multi-source | 2.234 | 1.830 – 2.728 | $3.03 \times 10^{-15}$ |
| **Exposure** (ref = Body text) | | | |
| Abstract | 1.361 | 1.185 – 1.564 | $1.37 \times 10^{-5}$ |
| Figure caption | 0.713 | 0.455 – 1.118 | 0.140 |
| Table | 0.649 | 0.463 – 0.911 | 0.0124 |
| **Consequence** (ref = Background knowledge) | | | |
| Experimental operation | 0.746 | 0.648 – 0.858 | $3.93 \times 10^{-5}$ |
| Identification conclusion | 1.240 | 1.062 – 1.446 | $6.35 \times 10^{-3}$ |
| **Year** (ref = 2005–2009) | | | |
| 2010–2014 | 0.880 | 0.748 – 1.034 | 0.121 |
| 2015–2019 | 0.796 | 0.685 – 0.925 | $2.92 \times 10^{-3}$ |
| 2020–2025 | 0.714 | 0.608 – 0.839 | $4.25 \times 10^{-5}$ |

## Supplementary Table S3. Fact-level mixed-effects logistic regression for G400

The model included 9,936 fact judgements from initial responses, covering 828 required facts, 400 questions and 329 articles. The random-intercept standard deviations were 2.307 for facts, 1.536 for questions and 0.141 for articles. Numerical status and specificity were fact-level attributes. Other attributes were assigned at the question level. CIs and *P* values use the Wald method.

| Term | OR | 95% CI | P |
|---|---:|---:|---:|
| (Intercept) | 0.2866 | 0.0748 – 1.097 | 0.0681 |
| **Model** (ref = GPT 6.1-sol) | | | |
| DeepSeek V4.1-Flash | 1.6216 | 1.3596 – 1.934 | $7.56 \times 10^{-8}$ |
| Gemini 3.8-Flash | 1.5713 | 1.3175 – 1.874 | $4.95 \times 10^{-7}$ |
| Qwen 3.8-27B | 0.0996 | 0.0801 – 0.124 | $1.60 \times 10^{-95}$ |
| **Knowledge type** (ref = Method, question level) | | | |
| Conclusion | 1.0028 | 0.5408 – 1.859 | 0.993 |
| Definition | 2.2543 | 0.8224 – 6.179 | 0.114 |
| Numerical | 0.4423 | 0.2014 – 0.971 | 0.0421 |
| **Numerical fact** (ref = Non-numerical, fact level) | | | |
| Numerical | 0.1626 | 0.0883 – 0.299 | $5.33 \times 10^{-9}$ |
| **Specificity** (ref = Single-paper, fact level) | | | |
| General knowledge | 6.3096 | 2.1900 – 18.179 | $6.45 \times 10^{-4}$ |
| Multi-source | 5.2047 | 3.2770 – 8.266 | $2.78 \times 10^{-12}$ |
| **Exposure** (ref = Body text, question level) | | | |
| Abstract | 0.6408 | 0.1488 – 2.760 | 0.550 |
| Figure caption | 12.2557 | 0.9357 – 160.520 | 0.0562 |
| Several places | 0.6058 | 0.2654 – 1.383 | 0.234 |
| Table | 12.0357 | 0.1162 – 1246.537 | 0.293 |
| **Consequence** (ref = Background knowledge, question level) | | | |
| Experimental operation | 0.4788 | 0.2443 – 0.938 | 0.0319 |
| Identification conclusion | 0.9923 | 0.4775 – 2.062 | 0.983 |
| **Year** (ref = 2005–2009, question level) | | | |
| 2010–2014 | 0.7610 | 0.1991 – 2.909 | 0.690 |
| 2015–2019 | 1.0336 | 0.2907 – 3.675 | 0.959 |
| 2020–2025 | 0.6017 | 0.1693 – 2.138 | 0.432 |

Estimates for Table and Figure caption are imprecise because these exposure categories contained only one and five questions, respectively. Three reduced models produced singular-fit warnings when we omitted knowledge type, numerical status or model identity in turn.

## Supplementary Table S4. Likelihood ratio tests of fixed effects

We removed each fixed effect in turn and compared the reduced model with the full model using a likelihood ratio test. The *P* values are unadjusted.

### S4a. Multiple-choice model

| Term | $\chi^2$ | df | P |
|---|---:|---:|---:|
| Knowledge type | 684.5 | 2 | $2.3 \times 10^{-149}$ |
| Specificity | 87.2 | 2 | $1.2 \times 10^{-19}$ |
| Exposure | 29.8 | 3 | $1.5 \times 10^{-6}$ |
| Consequence | 31.9 | 2 | $1.2 \times 10^{-7}$ |
| Year | 18.1 | 3 | $4.1 \times 10^{-4}$ |
| Model | 3567.9 | 3 | $< 10^{-300}$ |

### S4b. G400 fact-level model

| Term | $\chi^2$ | df | P |
|---|---:|---:|---:|
| Knowledge type | **8.3** | 3 | **0.040** |
| Numerical fact | 34.9 | 1 | $3.6 \times 10^{-9}$ |
| Specificity | 51.9 | 2 | $5.3 \times 10^{-12}$ |
| Exposure | **6.6** | 4 | **0.16** |
| Consequence | 7.2 | 2 | 0.028 |
| Year | **3.6** | 3 | **0.30** |
| Model | 993.1 | 3 | $5.6 \times 10^{-215}$ |

## Supplementary Table S5. Paired comparisons and Holm-adjusted *P* values

We used two-sided paired Wilcoxon signed-rank tests. Within each question set and metric, we applied the Holm correction to six model–model or four model–human comparisons. CIs for differences use 10,000 paired bootstrap replicates.

### S5a. Multiple-choice accuracy (7,410 paired questions)

| Comparison | Difference | 95% CI | P | Holm P |
| --- | ---: | ---: | ---: | ---: |
| GPT − Gemini | +0.052 | +0.043 – +0.061 | $5 \times 10^{-26}$ | $5 \times 10^{-26}$ |
| GPT − DeepSeek | +0.101 | +0.092 – +0.110 | $2.1 \times 10^{-115}$ | $8.3 \times 10^{-115}$ |
| GPT − Qwen | +0.201 | +0.190 – +0.211 | $1 \times 10^{-301}$ | $6.1 \times 10^{-301}$ |
| Gemini − DeepSeek | +0.049 | +0.040 – +0.058 | $1.7 \times 10^{-35}$ | $3.4 \times 10^{-35}$ |
| Gemini − Qwen | +0.149 | +0.139 – +0.159 | $1.2 \times 10^{-207}$ | $6 \times 10^{-207}$ |
| DeepSeek − Qwen | +0.100 | +0.090 – +0.110 | $6.6 \times 10^{-107}$ | $2 \times 10^{-106}$ |

### S5b. GK100 FCR (Wilcoxon tests on 44 article means)

| Comparison | Difference | 95% CI | P | Holm P |
| --- | ---: | ---: | ---: | ---: |
| GPT − Gemini | −0.001 | −0.027 – +0.031 | 1 | 1 |
| GPT − DeepSeek | −0.014 | −0.031 – +0.003 | 0.09 | 0.27 |
| GPT − Qwen | +0.154 | +0.104 – +0.204 | $8.8 \times 10^{-6}$ | $5.1 \times 10^{-5}$ |
| Gemini − DeepSeek | −0.013 | −0.041 – +0.009 | 0.28 | 0.57 |
| Gemini − Qwen | +0.154 | +0.102 – +0.209 | $1.2 \times 10^{-4}$ | $4.7 \times 10^{-4}$ |
| DeepSeek − Qwen | +0.168 | +0.116 – +0.221 | $8.5 \times 10^{-6}$ | $5.1 \times 10^{-5}$ |

### S5c. G400 FCR (Wilcoxon tests on 329 article means)

| Comparison | Difference | 95% CI | P | Holm P |
| --- | ---: | ---: | ---: | ---: |
| GPT − Gemini | −0.021 | −0.047 – +0.004 | 0.14 | 0.27 |
| GPT − DeepSeek | +0.019 | −0.006 – +0.045 | 0.19 | 0.27 |
| GPT − Qwen | +0.215 | +0.184 – +0.248 | $2.4 \times 10^{-27}$ | $9.5 \times 10^{-27}$ |
| Gemini − DeepSeek | +0.040 | +0.014 – +0.066 | 0.018 | 0.053 |
| Gemini − Qwen | +0.236 | +0.205 – +0.268 | $3.1 \times 10^{-31}$ | $1.9 \times 10^{-30}$ |
| DeepSeek − Qwen | +0.196 | +0.167 – +0.225 | $1.7 \times 10^{-27}$ | $8.5 \times 10^{-27}$ |

### S5d. Model–human differences (model minus human, paired by question)

| Question set | Questions / articles | Human | Model | Difference | 95% CI (question-level) | Holm P (question-level) |
| --- | :---: | ---: | --- | ---: | ---: | ---: |
| Multiple-choice | 50 / 50 | 0.950 | GPT 0.720 | −0.230 | −0.357 – −0.113 | $1.05 \times 10^{-3}$ |
| | | | Gemini 0.673 | −0.277 | −0.407 – −0.157 | $3.63 \times 10^{-4}$ |
| | | | DeepSeek 0.607 | −0.343 | −0.470 – −0.217 | $6.40 \times 10^{-5}$ |
| | | | Qwen 0.433 | −0.517 | −0.620 – −0.407 | $1.80 \times 10^{-7}$ |
| GK100 | 25 / 19 | 0.703 | GPT 0.982 | +0.279 | +0.188 – +0.371 | $3.52 \times 10^{-4}$ |
| | | | Gemini 0.987 | +0.283 | +0.196 – +0.376 | $3.52 \times 10^{-4}$ |
| | | | DeepSeek 0.987 | +0.283 | +0.193 – +0.372 | $3.52 \times 10^{-4}$ |
| | | | Qwen 0.909 | +0.206 | +0.099 – +0.307 | $1.49 \times 10^{-3}$ |
| G400 | 50 / 50 | 0.771 | GPT 0.395 | −0.376 | −0.487 – −0.265 | $1.12 \times 10^{-6}$ |
| | | | Gemini 0.373 | −0.398 | −0.508 – −0.287 | $1.12 \times 10^{-6}$ |
| | | | DeepSeek 0.447 | −0.324 | −0.433 – −0.218 | $5.32 \times 10^{-6}$ |
| | | | Qwen 0.147 | −0.624 | −0.705 – −0.544 | $2.98 \times 10^{-9}$ |

For each question, we compared the mean of six researchers’ scores with the mean of three initial model responses, using multiple-choice accuracy or open-ended FCR. Article-level pairing yielded the same *P* values as question-level pairing for the multiple-choice and G400 subsets, each of which had one question per article. For the 19 articles in the GK100 subset, the largest Holm-adjusted *P* value from article-level tests was 0.00287.